\documentclass[10pt,letterpaper,twocolumn]{article}
\ifdefined\pdfminorversion\pdfminorversion=7\relax\fi
\usepackage[T1]{fontenc}
\usepackage{times}
\usepackage[letterpaper,margin=0.75in,top=0.83in,bottom=0.87in,footskip=29pt,columnsep=0.28in]{geometry}
\usepackage{amsmath,amssymb,mathtools,dsfont}
\usepackage{graphicx,booktabs,placeins}
\usepackage{microtype}
\usepackage{enumitem}
\usepackage[font=small,labelfont=bf,labelsep=period,skip=5pt]{caption}
\usepackage{titlesec,titletoc}
\usepackage[numbers,sort&compress]{natbib}
\usepackage{xcolor}
\definecolor{linkcolor}{HTML}{184F77}
\usepackage[unicode,colorlinks,allcolors=linkcolor,bookmarksnumbered]{hyperref}

\newcommand{\mathbbm}[1]{\mathds{#1}}
\setlist[itemize]{noitemsep,leftmargin=*,topsep=3pt}
\renewcommand{\topfraction}{.92}
\renewcommand{\dbltopfraction}{.92}
\renewcommand{\textfraction}{.06}
\renewcommand{\floatpagefraction}{.74}
\renewcommand{\dblfloatpagefraction}{.74}
\titleformat{\section}{\large\bfseries\raggedright}{\thesection}{.6em}{}
\titleformat{\subsection}{\normalsize\bfseries\raggedright}{\thesubsection}{.55em}{}
\titleformat{\subsubsection}{\normalsize\bfseries\raggedright}{\thesubsubsection}{.55em}{}
\titlespacing*{\section}{0pt}{11pt plus 2pt minus 2pt}{5pt}
\titlespacing*{\subsection}{0pt}{8pt plus 1pt minus 2pt}{4pt}
\titlespacing*{\subsubsection}{0pt}{7pt}{3pt}
\titlecontents{section}[1.3em]{\addvspace{4pt}\bfseries}{\contentslabel{1.3em}}{}{\hfill\contentspage}
\titlecontents{subsection}[3.6em]{}{\contentslabel{2.3em}}{}{\titlerule*[.5pc]{.}\contentspage}
\renewenvironment{abstract}{\section*{Abstract}\noindent}{\par}
\newcommand{\PaperTitle}{Out of View, Still in Motion: Dynamic Entity Re-entry in Video World Models}
\title{Out of View, Still in Motion:\\Dynamic Entity Re-entry in Video World Models}
\author{%
  Yansong Zhu\textsuperscript{1,4,*}\quad
  Shaohao Rui\textsuperscript{1,2,3,*}\quad
  Xiaofeng Mao\textsuperscript{1,2,4,*}\quad
  Chaoyang Zhang\textsuperscript{1,2,5}\quad
  Weijie Ma\textsuperscript{1,2,\textdagger}\\[4pt]
  \normalsize \textsuperscript{1}LynnReal AI\qquad \textsuperscript{2}Shanghai Innovation Institute\qquad \textsuperscript{3}Shanghai Jiao Tong University\\[1pt]
  \normalsize \textsuperscript{4}Fudan University\qquad \textsuperscript{5}Xi'an Jiaotong University\\[2pt]
  \small\textsuperscript{*}These authors contributed equally.\qquad
  \textsuperscript{\textdagger}Corresponding author.}
\date{}
\hypersetup{
  pdftitle={\PaperTitle},
  pdfauthor={Yansong Zhu, Shaohao Rui, Xiaofeng Mao, Chaoyang Zhang, Weijie Ma},
  pdfkeywords={video world model, video generation}
}

\makeatletter
\renewcommand{\@maketitle}{%
  \begin{center}
    {\fontsize{18}{21}\selectfont\bfseries \@title\par}
    \vspace{7pt}{\large\begin{tabular}[t]{c}\@author\end{tabular}\par}
    \vspace{3pt}{\small \href{https://github.com/LynnReal-AI/ReentryMem}{Code}\quad|\quad\href{https://reentrymem-project.pages.dev/}{Project page}\par}
  \end{center}
  \vspace{4pt}}
\makeatother

\begin{document}
\maketitle
\begin{abstract}
Recent advances in video world models enable realistic and controllable simulation, yet long-horizon dynamic memory remains challenging when evolving entities leave the field of view and later return.
Existing memory metrics can assign similar scores to distinct recovery failures.
We introduce a phase-aware evaluation protocol that separately measures entity reappearance, identity consistency, and post-re-entry temporal stability.
Using this protocol, we find that recovery failures persist even when the complete observation history remains accessible.
Controlled experiments show that entity-region-weighted training strengthens identity recovery, while stochastic sampling correction improves temporal matching.
Applying these interventions selectively requires entity localization during denoising, when intermediate predictions remain noisy latent representations.
Obtaining regions through RGB-based segmentation would require intermediate decoding and additional segmentation calls.
These findings motivate \textbf{ReentryMem}, a self-localized framework that identifies entity regions directly from noisy video latents through model-internal text cross-attention.
The shared localization mechanism guides entity-weighted flow matching during training and localized overshooting with re-noising during inference, without additional memory modules or architectural modifications.
Experiments on two video backbones demonstrate the effectiveness of this approach.
On the main evaluation, ReentryMem improves subject consistency from 0.8204 to 0.8378 and temporal consistency match from 0.9154 to 0.9318 over the baseline.
Under block-causal attention, temporal consistency match increases from 0.8506 to 0.9116.
Qualitative results further illustrate applicability to multiple entities, scene interactions, and changing backgrounds.
\end{abstract}

\begingroup
\setlength{\textfloatsep}{10pt plus 2pt minus 2pt}
\setlength{\dbltextfloatsep}{10pt plus 2pt minus 2pt}
\setlength{\floatsep}{6pt plus 2pt minus 2pt}
\setlength{\dblfloatsep}{6pt plus 2pt minus 2pt}
\setlength{\intextsep}{8pt plus 2pt minus 2pt}
\captionsetup[figure]{skip=6pt}
\captionsetup[table]{skip=4pt}
\setlength{\abovedisplayskip}{6pt plus 2pt minus 2pt}
\setlength{\belowdisplayskip}{6pt plus 2pt minus 2pt}
\setlength{\abovedisplayshortskip}{3pt plus 2pt}
\setlength{\belowdisplayshortskip}{4pt plus 2pt minus 2pt}
\raggedbottom
\newcommand{\MainResultsTable}{%
\begin{table*}[t]
\centering
\caption{
\textbf{Performance comparison with recent video world models and
memory-oriented methods.}
Rea-Score, SC, and TCM follow Sec.~\ref{sec:evaluation}; their controlled
scores average seeds 42 and 43.
Cam.\ Gain measures camera-displacement amplitude ($1$ is ideal).
ReentryMem-Train adds self-localized entity supervision to Baseline, and ReentryMem-Full
further applies localized overshooting at inference.
Models receive the same history through model-specific adapters
(Appendix~\ref{app:D3_conditioning}).
DSC denotes our crop-based reproduction; its aggregation and frame convention
are specified in Appendix~\ref{app:foreground_reference}.
Bold/underlined denote best/second-best results.
$^\dagger$ Official code, trained on our data.
}
\label{tab:main_results}

{
\renewcommand{\arraystretch}{0.85}
\setlength{\aboverulesep}{1pt}
\setlength{\belowrulesep}{1.5pt}
\resizebox{\textwidth}{!}{
\begin{tabular}{lccc c ccc}
\toprule
& \multicolumn{3}{c}{Dynamic Memory}
& \multicolumn{1}{c}{Camera}
& \multicolumn{3}{c}{Existing Metrics} \\
\cmidrule(lr){2-4}
\cmidrule(lr){5-5}
\cmidrule(lr){6-8}

Method
& Rea-Score $\uparrow$
& SC $\uparrow$
& TCM $\uparrow$
& Cam.\ Gain $\rightarrow 1$
& ObjCons $\uparrow$
& SubjCons $\uparrow$
& DSC $\uparrow$ \\
\midrule

\multicolumn{8}{l}{\textit{Released world models}} \\

Matrix-Game 3.5~\citep{qian2026matrix}
& 90.6
& .7548
& .9144
& .638
& \textbf{.6732}
& \textbf{.8156}
& .8459 \\

EchoWM~\citep{zhang2026echowm}
& 91.1
& .7495
& .8796
& .421
& \underline{.6551}
& .7622
& .8199 \\

SANA-WM~\citep{zhu2026sana}
& \underline{97.8}
& .7734
& .8979
& .345
& .6493
& .7982
& .8178 \\

HY-WorldPlay 1.5~\citep{sun2025worldplay}
& 86.1
& .7780
& .9107
& .534
& .6122
& \underline{.8020}
& .8490 \\

LingBot-World-V2~\citep{gao2026infinite}
& 96.6
& .8115
& \underline{.9232}
& .634
& .6402
& .7761
& .8361 \\

\midrule

\multicolumn{8}{l}{\textit{Memory-oriented method}} \\

HyDRA~\citep{chen2026out}$^\dagger$
& 78.9
& .7465
& .9071
& .668
& .6193
& .7669
& .8486 \\

\midrule

\multicolumn{8}{l}{\textit{Controlled comparison}} \\

Baseline
& 96.1
& .8204
& .9154
& \textbf{1.064}
& .6536
& .7658
& .8720 \\

ReentryMem-Train
& \textbf{99.2}
& \textbf{.8380}
& .9231
& 1.093
& .6520
& .7670
& \textbf{.8757} \\

ReentryMem-Full
& 97.2
& \underline{.8378}
& \textbf{.9318}
& \underline{1.091}
& .6513
& .7659
& \underline{.8750} \\

\bottomrule
\end{tabular}
}
}
\end{table*}
}

\newcommand{\CausalResultsTable}{%
\begin{table}[!tbp]
\centering
\caption{\textbf{Recovery with block-causal attention.} All variants use matched training and generation attention on the same 180 scenes. Full uses Train weights with localized sampling. Complete metrics and valid counts appear in Appendix~\ref{app:causal_extension}.}
\label{tab:causal_main}
\small
\setlength{\tabcolsep}{3pt}
\begin{tabular*}{\linewidth}{@{\extracolsep{\fill}}lrrrr@{}}
\toprule
Method & Rea (\%)$\uparrow$ & SC$\uparrow$ & TCM$\uparrow$ & Cam. \\
\midrule
Baseline & 91.7 & .7924 & .8506 & 1.112 \\
ReentryMem-Train & 96.7 & .8345 & .8850 & 1.152 \\
ReentryMem-Full & \textbf{97.2} & \textbf{.8413} & \textbf{.9116} & 1.149 \\
\bottomrule
\end{tabular*}
\end{table}
}

\section{Introduction}
\label{sec:introduction}

Recent video world models have advanced rapidly from short video
synthesis toward controllable interaction and increasingly long generation
\citep{qian2026matrix,gao2026infinite,zhang2026echowm,zhu2026sana,team2026dreamx,huang2026solarwm,sun2025worldplay}.
However, controllability and generation duration alone do not guarantee
a coherent world state. When a dynamic entity leaves the camera's field
of view and later returns, a persistent world model should recover its
identity together with a state consistent with its ongoing evolution.
We refer to this capability as long-horizon dynamic memory
\citep{chen2026out,zhang2026mbench,chen2026memobench}.

Existing approaches to long-horizon memory primarily preserve historical
information by extending temporal context or storing and retrieving past
observations, geometry, or scene states
\citep{xiao2026worldmem,duan2026liveworld,wu2026video}.
Dynamic memory introduces an additional requirement. Recovering an entity
after absence requires access to its historical appearance and consistency
with its subsequent evolution. This requirement remains comparatively underexplored
\citep{chen2026out,duan2026liveworld,xue2026ring,zhang2026tinyhistory,zhang2026frame}.

Studying dynamic memory first requires an evaluation that distinguishes
different recovery outcomes. Existing metrics primarily assess re-detection,
reconstruction, visual consistency, or motion smoothness
\citep{zhang2026mbench,chen2026memobench,chen2026out}, and can assign similar
scores to qualitatively different failures. An entity may return with an
incorrect identity or temporal behavior inconsistent with the target while
still receiving high scores. Successful reappearance alone therefore does
not establish that the same entity returns with consistent temporal behavior.
We introduce a phase-aware protocol that
separately measures entity reappearance, subject consistency, and temporal
stability after re-entry, providing complementary views of dynamic recovery.

Using this protocol, we find recovery failures even under full-context
bidirectional generation, where the complete observation history remains
accessible. Retaining historical information alone is therefore insufficient,
raising the question of how models use historical entity evidence during
generation. Self-attention probes reveal reproducible connections to
historical entity regions, and checkpoints with better recovery show
stronger entity-focused retrieval. However, directly amplifying these connections yields inconsistent
improvements, suggesting that stronger retrieval attention does not
necessarily translate into better recovery.

These observations motivate us to explore interventions focused on the entity's spatial region. During training, increasing
the contribution of ground-truth regions to the flow-matching objective
improves subject consistency, supporting spatially focused supervision
as a way to strengthen entity recovery. At inference, stochastic sampling correction
complements training by improving temporal matching after re-entry.
Uniform correction can compromise full-frame fidelity, motivating selective
updates within dynamic entity regions while retaining the base update
elsewhere. These findings motivate entity-focused training and localized sampling.

Both interventions require reliable, frame-dependent entity localization
as the generated content evolves during denoising. External segmentation models operate
on RGB frames; intermediate use would require repeated decoding and
segmentation, followed by mapping the regions back to latent space.
We examine semantic associations already learned by text-conditioned
video generators. Attention responses to entity descriptions exhibit
spatially structured patterns within video latents, providing an internal
localization cue. Separating entity presence from spatial extent yields
regions directly from noisy latents for adaptive guidance. Reading these
regions from the current denoising state allows frame-dependent localization to be updated
before the final RGB frames are available.

Building on these insights, we introduce \textbf{ReentryMem}, a self-localized
framework that shares this internal localization mechanism across training and inference.
Entity-weighted flow matching strengthens identity recovery, while localized
overshooting and re-noising improve temporal matching with limited changes
to the surrounding scene. The framework requires no per-sample target masks,
additional memory modules, or architectural modifications.
Comparisons with released world models and controlled experiments on
Wan2.2 and LTX-2.5 demonstrate complementary improvements in identity recovery
and temporal matching, including under block-causal attention.
Qualitative results illustrate applicability to multiple entities,
scene interactions, and changing backgrounds.
Our contributions are summarized as follows:
\begin{itemize}
    \item We introduce a phase-aware evaluation protocol separating entity
    reappearance, identity consistency, and temporal stability. Evaluation
    and attention analysis characterize recovery failures even when the
    complete observation history remains accessible.

    \item We propose \textbf{ReentryMem}, which derives entity regions from
    internal text cross-attention. A shared localization mechanism guides
    entity-weighted training and selective correction during sampling.

    \item We demonstrate complementary improvements in identity recovery and
temporal matching across two video backbones. Block-causal evaluations
and qualitative comparisons further establish applicability.
\end{itemize}

\section{Related Work}
\label{sec:related_work}

\noindent \textbf{Long-horizon world models and dynamic memory.}
Recent video generators support camera, action, and history
conditioning for interactive world simulation
\citep{qian2026matrix,gao2026infinite,zhang2026echowm,zhu2026sana,team2026dreamx,mao2025yume,sun2025worldplay,mao2026lynnrealomninativemultimodalvideo,rui2026lynnrealhandunlockingworldinteraction,zhang2026handividhighqualitydatasethanddriven}.
Advances in backbone adaptation, scalable training, and interaction
optimization support longer and more controllable rollouts
\citep{rui2026biwmadvancingopensourceinteractive,mao2026lynnrealomni20scalingagentic,huang2026solarwm,yin2025slow,huang2026self,wang2026worldcompass}.
Maintaining consistency across rollouts requires preserving
information from earlier observations. Existing methods extend temporal
context or retain historical views, geometry, and world state for
generation
\citep{xiao2026worldmem,li2025vmem,wu2026video,huang2025memory,wu2026geometry,wu2025pack,duan2026long,xue2026ring,zhang2026matrix,mao2026packforcingshortvideotraining}.
Dynamic entities introduce an additional requirement, since their state
evolves outside the field of view. Recent work addresses
this setting through hybrid retrieval, persistent state evolution, and
event reasoning
\citep{chen2026out,duan2026liveworld,wang2026worlddirector,bie2026evoworld}.
We examine recovery when relevant history remains available, focusing
on how it is used during generation. ReentryMem uses a shared readout of
entity regions from text cross-attention to focus training supervision and
sampling correction within the backbone, complementing methods that
expand memory or explicitly evolve world state.

\noindent \textbf{Evaluation of long-horizon memory.}
Benchmarks evaluate long-horizon memory through entity recall,
re-detection, reconstruction, visual consistency, and motion-related metrics
\citep{zhang2026mbench,chen2026memobench,chen2026out}.
While informative, these measures can conflate distinct failures.
An entity may fail to return, reappear with a different identity,
or show temporal behavior differing from the target.
Our phase-aware protocol separately measures reappearance, foreground
identity consistency, and descriptor-level temporal stability matching,
providing complementary views of recovery after an out-of-view interval.

\noindent \textbf{Internal correspondence and generative control.}
Video diffusion models exhibit correspondence structure in internal
representations. Track4Gen improves generation with point-tracking
supervision~\citep{jeong2025track4gen}, DiffTrack identifies temporal
correspondence in query--key similarities~\citep{nam2026emergent}, and
MVTrack4Gen extends this analysis to camera-conditioned multi-view
generation~\citep{lee2026mvtrack4gen}.
We investigate whether retrieval of observed entities remains
detectable after out-of-view intervals and whether routing
can be directly controlled. Retrieval appears in reproducible attention
structures, while direct steering gives inconsistent gains.
ReentryMem uses text cross-attention as a spatial cue for entity-weighted
supervision and localized sampling, with separate decisions for
presence and spatial extent.

\begin{figure*}[t]
    \centering
    \includegraphics[width=\linewidth]{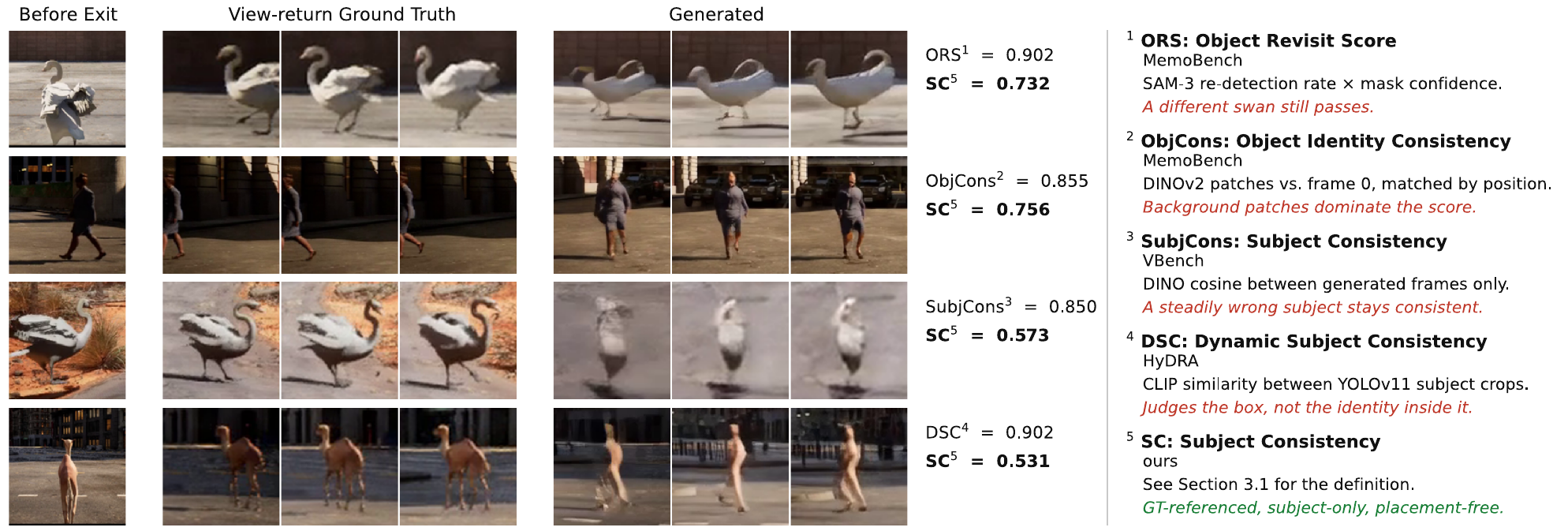}
    \caption{
    \textbf{Metric responses to wrong-identity re-entry examples.}
    Each row shows one clip in which the subject leaves the view and later
    returns: left to right, the frame before exit, the ground-truth re-entry,
    and the generated re-entry, in which a \emph{different} instance
    reappears.
    Object Revisit Score and Object Identity Consistency
    (MemoBench~\citep{chen2026memobench}), Subject Consistency
    (VBench~\citep{huang2024vbench}), and Dynamic Subject Consistency
    (HyDRA~\citep{chen2026out}) score all four failures high (0.85--0.90),
    whereas SC drops to 0.53--0.76.
    }
    \label{fig:metric_limitations}
\end{figure*}

\section{Long-Horizon Dynamic Memory}
\subsection{Phase-Aware Long-horizon Dynamic Memory Evaluation}
\label{sec:evaluation}
Existing metrics capture useful parts of this problem. ORS from
MemoBench~\citep{chen2026memobench} measures re-detection, ObjCons compares
DINOv2~\citep{oquab2023dinov2} correspondence, and VBench Subject Consistency~\citep{huang2024vbench}
measures within-video coherence. DSC~\citep{chen2026out} supplies a
GT-referenced comparison of subject appearance using CLIP features.
Figure~\ref{fig:metric_limitations} illustrates wrong-identity examples in
which these measures remain high while foreground SC decreases.
Examples appear in Appendix~\ref{app:metric_limitations}.

We evaluate three complementary axes:
\emph{reappearance} (Rea-Score), \emph{subject consistency} (SC), and \emph{temporal recovery} (TCM).
All methods use the same ground-truth re-entry boundary, so the axes are measured over comparable phases.
Generated subject regions are obtained with a frozen tracking--redetection pipeline, where appearance cues are used only for candidate association, not for existence decisions.
Implementation details appear in Appendix~\ref{app:evaluation_protocol}.

\noindent \textbf{Reappearance Score (Rea-Score).}
For each sample $i$, let $n_G^{(i)}$ denote the number of valid generated-subject frames after the re-entry boundary, and define $r_i=\delta[n_G^{(i)}\geq 5]$\footnote{$\delta[\cdot]$ denotes the discrete delta: it equals $1$ when the enclosed condition holds and $0$ otherwise, i.e., the indicator function.}. The Rea-Score is then computed as $\mathrm{Rea\text{-}Score}=\frac{1}{N}\sum_{i=1}^{N} r_i$.

\noindent \textbf{Subject Consistency (SC).}
For samples with a valid reappearance ($r_i=1$), let $\mathbf f_G$ and $\mathbf f_T$ denote foreground descriptors aggregated over the generated and target post-entry segments. We define $\mathrm{SC}=\cos(\mathbf f_G,\mathbf f_T)$, which measures whether the returned subject matches the target \emph{instance} rather than an object of the same category. The comparison uses GT foreground descriptors to reduce the scene's influence on identity measurement.

\noindent \textbf{Temporal Consistency Match (TCM).}
We characterize the temporal stability of a foreground descriptor sequence
\(X=\{\mathbf f_t\}\) over lags \(\ell=1,\ldots,8\) as
\begin{equation}
C(X)
=
\frac{1}{L}
\sum_{\ell=1}^{L}
\frac{1}{|\mathcal P_\ell|}
\sum_{(t,t+\ell)\in\mathcal P_\ell}
\cos(\mathbf f_t,\mathbf f_{t+\ell}),
\qquad L=8 .
\end{equation}
Here, $\mathcal P_\ell$ denotes the set of valid frame pairs $(t, t+\ell)$ within the sequence.
Since higher temporal stability is not necessarily preferable---a nearly frozen subject can also achieve a high \(C(X)\)---we compare the stability of the generated and target sequences:
\begin{equation}
\mathrm{TCM}
=
\frac{\min(C(G),C(T))}
{\max(C(G),C(T))},
\end{equation}
where \(G\) and \(T\) denote the generated and target foreground descriptor sequences. TCM approaches \(1\) when both sequences exhibit similar descriptor-level temporal stability, and decreases when the generation is either more static or more variable than the target. Unlike SC, TCM can be evaluated whenever temporal consistency is estimable and does not require successful reappearance.

\noindent \textbf{Complementarity.}
The three measures address different aspects of re-entry.
Rea-Score measures whether the subject returns, SC compares the returned
subject's identity with the target, and TCM compares their descriptor-level
temporal stability. A subject can reappear with the wrong identity, and
recovering its appearance alone does not ensure comparable temporal
behavior. SC and TCM also show distinct empirical responses.
Approximately one third of paired samples exhibit high SC with low TCM,
or low SC with high TCM. Appendix~\ref{app:metric_validation} provides
sample-level comparisons and controlled intervention analyses.
Time-aligned foreground comparisons appear in Appendix~\ref{app:foreground_reference}.

\begin{figure*}[t]
    \centering
    \includegraphics[width=.90\textwidth]{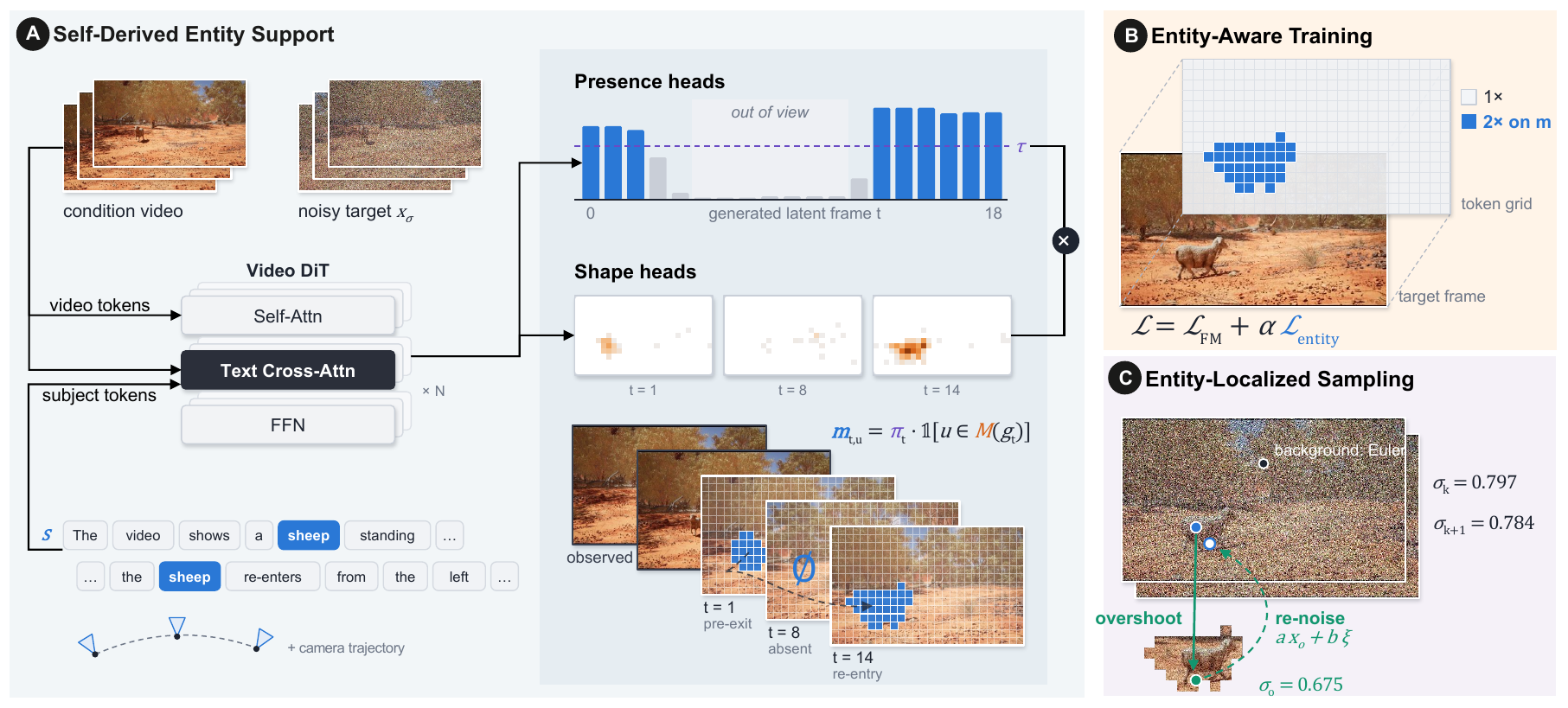}
    \caption{
    \textbf{Overview of ReentryMem.}
    \textbf{(A)} Calibrated text cross-attention heads determine entity presence
    and spatial extent. Frames judged to contain no entity receive an empty
    region.
    \textbf{(B)} The extracted regions receive additional flow-matching weight
    during training.
    \textbf{(C)} During sampling, the regions select the latents that undergo
    overshooting and re-noising. Other generated latents follow the base Euler
    update, and observed latents remain fixed.
    }
    \label{fig:method}
\end{figure*}

\subsection{Understanding Information Utilization in Dynamic Memory}
\label{sec:attention}

\noindent \textbf{Entity retrieval is observable.}
We probe the relative self-attention density from pre-exit subject queries
to historical subject and background keys. Retrieval is concentrated in
reproducible layer--head structures. The better-recovery checkpoint shows
stronger retrieval in all 22 paired scenes, and entity supervision shifts
retrieval upward across matched training steps.

\noindent \textbf{Testing direct attention control.}
We test whether strengthening attention toward historical entity keys
improves recovery. Direct attention bias yields inconsistent gains across
training budgets, despite the reproducible retrieval patterns.
We next investigate spatially focused supervision and sampling, using
text cross-attention to identify the entity regions.
Appendix~\ref{app:attention} details the probes, matched comparisons,
and interventions.

\section{ReentryMem}
\label{sec:method}

Increasing the flow-matching weight within ground-truth entity regions
improves subject consistency under an otherwise unchanged training recipe
(Appendix~\ref{app:C1_oracle}). We use this result to motivate entity-focused
supervision, alongside localized stochastic correction for temporal matching
during inference. Both interventions require frame-dependent entity regions.
ReentryMem reads these regions from text cross-attention, using the caption
tokens referring to an entity as a semantic cue. This shared latent-space
localization guides the training loss and sampling updates
(Figure~\ref{fig:method}).

\subsection{Video Generation Setup}
\label{sec:video_generation_setup}

Given an observed video prefix, a text description, and camera controls, we
generate a video continuation. An entity that leaves the camera's field of
view should return with a consistent appearance and temporal behavior.

We build on latent video generators trained with flow matching
\citep{liu2022flow,albergo2025stochastic,wan2025wan}. A pretrained video autoencoder encodes the target
frames into clean latents $x_0$. Training samples interpolate between these
latents and Gaussian noise,
\begin{equation}
x_\sigma=(1-\sigma)x_0+\sigma\epsilon,
\qquad \epsilon\sim\mathcal N(0,I).
\label{eq:method_flow_interpolation}
\end{equation}
The model $v_\theta(x_\sigma,\sigma,y)$ predicts the velocity
$\epsilon-x_0$, where $y$ collects the observed prefix, text, and camera
controls. The standard objective averages the prediction error over the
generated latents. At inference, Euler updates follow a decreasing noise
schedule to transform Gaussian noise into a clean video latent~\citep{mao2026understandingdiffusionaccelerationmethods}. The observed prefix
remains fixed throughout denoising, and the decoder maps the final latents
back to video frames.

\subsection{Localizing Entity Regions}
\label{sec:self_support}

Training and sampling both require a region for the specified entity
in each latent frame. We obtain this region from text cross-attention
between the current video representation and the entity description.
For each video token, we sum the attention assigned to the caption
tokens referring to the entity and pool these responses over selected
cross-attention heads,
\begin{equation}
R_{t,u}(\mathcal H)
=\frac{1}{|\mathcal H|}
\sum_{h\in\mathcal H}\sum_{j\in\mathcal S}A^h_{t,u,j},
\label{eq:entity_attn}
\end{equation}
where $\mathcal S$ contains the entity's caption tokens, $t$ indexes latent
frames, $u$ indexes spatial video tokens, and $h$ identifies a head and its
layer. The response $R$ indicates where the video features attend to the
entity description.

The readout determines whether the entity is present and which spatial
region it occupies. A spatial attention map has a maximum in every frame,
including frames where the entity is absent. Presence detection allows
these absent frames to receive an empty region.
We use one head set for presence detection and another for spatial extent.
The head sets and extraction thresholds are selected using annotated
calibration clips and then fixed for each backbone. This calibration
establishes a shared extraction rule without an additional localization
network or per-scene adjustment.

Write $p_{t,u}=R_{t,u}(\mathcal H_p)$ and
$g_{t,u}=R_{t,u}(\mathcal H_g)$ for the presence and shape responses.
We standardize $p$ over the generated segment to obtain
$z_{t,u}=(p_{t,u}-\mu_p)/(s_p+\varepsilon)$, where $\mu_p$ and $s_p$
are its mean and standard deviation. This common normalization allows an
absent frame to have a lower response than a visible one.
Let $B_t$ threshold $g_t$ at
$g_{t,\min}+\tau_g(g_{t,\max}-g_{t,\min})$.
The frame decision and binary region are
\begin{equation}
\begin{aligned}
d_t&=\mathbbm{1}\!\left[\operatorname{med}_3
\!\left(\max_u z_{t,u}\right)>\tau_p\right],\\
m_t&=d_t\,\mathcal D_1\!\left(\mathcal C_{\rm peak}(B_t)\right).
\end{aligned}
\label{eq:method_entity_region}
\end{equation}
Here $\operatorname{med}_3$ smooths scores across three frames,
$\mathcal C_{\rm peak}$ retains the component containing the spatial
maximum, and $\mathcal D_1$ dilates it by one token. The masks are
expanded to latent resolution, with empty regions when $d_t=0$.

The regions are updated from the current denoising state using fixed
extraction rules, without RGB decoding or external segmentation. After
calibration, training and sampling require no per-sample ground-truth masks.
Appendices~\ref{app:C2_support} and~\ref{app:C3_noise} describe the extraction settings.

\subsection{Entity-Weighted Training}
\label{sec:entity_training}

Under the standard flow-matching objective, a small entity contributes only
a small fraction of the latent elements over which the loss is averaged.
We increase its contribution by assigning additional weight to the extracted
region. The region is read without gradients and held fixed during the
loss update. Let $\mathcal M_\theta$ denote the extraction procedure above.
At high noise, we read from a lower-noise copy of the same training example,
\begin{equation}
\begin{aligned}
\sigma_r&=\min(\sigma,\sigma_{\rm read}^{\max}),\\
\bar m&=\operatorname{sg}\!\left[
\mathcal M_\theta((1-\sigma_r)x_0+\sigma_r\epsilon,\sigma_r,y)\right],
\end{aligned}
\label{eq:method_training_readout}
\end{equation}
where $\operatorname{sg}$ stops gradients. The copy shares the original
Gaussian draw $\epsilon$; observed latents remain fixed. Velocity prediction
and the loss still use the original $\sigma$, preserving the training noise
distribution. Writing $u_i=(\epsilon-x_0)_i$ for the velocity target, we use
\begin{equation}
\mathcal L
=\frac{1}{N}\sum_{i=1}^{N}
(1+\alpha\bar m_i)
\left\|v_{\theta,i}-u_i\right\|^2.
\label{eq:entity_loss}
\end{equation}
Here $N$ counts generated latent elements, with spatial masks broadcast
across channels. We set
$\alpha=1$, giving selected elements weight $2$ and all others weight $1$.
Since $\bar m$ is detached, the prediction gradient is
\begin{equation}
\frac{\partial\mathcal L}{\partial v_{\theta,i}}
=\frac{2}{N}(1+\alpha\bar m_i)(v_{\theta,i}-u_i).
\label{eq:method_entity_gradient}
\end{equation}
The common denominator $N$ gives each selected element the same additional
weight regardless of entity size. An empty mask recovers the standard
objective, and region extraction is excluded from the gradient path.
Appendix~\ref{app:C3_noise} details the readout cap.

For multi-entity training, we extract a region for each specified entity and
average their additional loss terms, each normalized by $N$. A single entity
recovers Eq.~\ref{eq:entity_loss}. Optimization settings are given in
Appendix~\ref{app:C4_training}.

\subsection{Localized Sampling Correction}
\label{sec:localized_sampling}

Entity-weighted training strengthens identity recovery. During sampling,
we use the same localization mechanism to improve post-re-entry temporal
matching through stochastic correction. At each applicable denoising step,
correction acts within the extracted entity regions, while other latents
retain the base Euler update.

A prescribed family of time-dependent distributions can be described by
both probability-flow ODEs and stochastic dynamics
\citep{song2020score,albergo2025stochastic}. This perspective motivates
introducing stochastic correction along the denoising path.
Selected latents overshoot the next denoising step. Rescaling and
re-noising then match its signal and noise scales.

\MainResultsTable

Consider a step from $\sigma_k$ to $\sigma_{k+1}$, with
$\Delta\sigma_k=\sigma_k-\sigma_{k+1}>0$. Let $m_{k,i}$ be the current
entity mask, set to zero on observed latents and above the calibrated
sampling-noise threshold. The mask makes the overshoot level depend on
location. Each generated element follows
\begin{equation}
\begin{aligned}
\sigma_{o,i}&=\max(0,\sigma_{k+1}-c\,m_{k,i}\Delta\sigma_k),\\
x_{o,i}&=x_{k,i}+(\sigma_{o,i}-\sigma_k)v_{k,i},\\
x_{k+1,i}&=a_i x_{o,i}+b_i\xi_i,
\qquad \xi_i\sim\mathcal N(0,1).
\end{aligned}
\label{eq:localized_sampling_update}
\end{equation}
Here $v_k$ is the velocity used by the base sampler, and $c$ controls the
additional step toward a cleaner state. For the reference interpolation
$x_{o,i}=(1-\sigma_{o,i})x_{0,i}+\sigma_{o,i}\epsilon_i$, matching the
scheduled signal and noise scales requires
$a_i(1-\sigma_{o,i})=1-\sigma_{k+1}$ and
$(a_i\sigma_{o,i})^2+b_i^2=\sigma_{k+1}^2$. Solving gives
\begin{equation}
\begin{aligned}
a_i&=\frac{1-\sigma_{k+1}}{1-\sigma_{o,i}},\\
b_i&=\sqrt{\max\!\left(\sigma_{k+1}^2-(a_i\sigma_{o,i})^2,0\right)}.
\end{aligned}
\label{eq:method_sampling_coefficients}
\end{equation}
The fresh noise compensates for the cleaner overshot state under this
reference model. When $m_{k,i}=0$, the coefficients become $a_i=1$ and
$b_i=0$, recovering the base Euler update at that element.
ReentryMem supplies calibrated video-entity regions through presence/shape
separation, empty regions on predicted absence frames, and noise-dependent
gating. The same region readout provides the training weights.
Appendix~\ref{app:C5_sampling} gives the derivation and its relation to
prior sampling methods.

The inference threshold is selected separately from the training readout cap
(Appendix~\ref{app:C3_noise}). For multiple specified entities, correction
is applied within the union of their independently extracted regions.

The mask is read from the velocity forward, preserving the number of
denoiser evaluations. ReentryMem-Train uses the base sampler;
ReentryMem-Full uses the same weights with localized correction. Sampling
settings and costs are given in Appendices~\ref{app:C5_sampling}--\ref{app:C6_cost}.

\section{Experiments}
\label{sec:experiments}

We evaluate ReentryMem on Wan2.2-TI2V-5B~\citep{wan2025wan} and
LTX2.5-22B~\citep{hacohen2026ltx} using HM-World~\citep{chen2026out}.
Controlled training uses 7,976 clips. Each sequence contains 77 observed
and 76 generated frames. The main comparison uses 180 held-out sequences
whose entity--trajectory groups are absent from the training manifests,
preventing cross-view overlap. Baseline uses the standard objective,
Train adds entity-weighted supervision, and Full applies localized sampling
to the Train checkpoint. The appendix specifies training settings,
conditioning adapters, and additional evaluations.

\subsection{Quantitative Results}
\label{sec:quantitative}

\begin{figure}[!htbp]
\centering
\includegraphics[width=\linewidth]{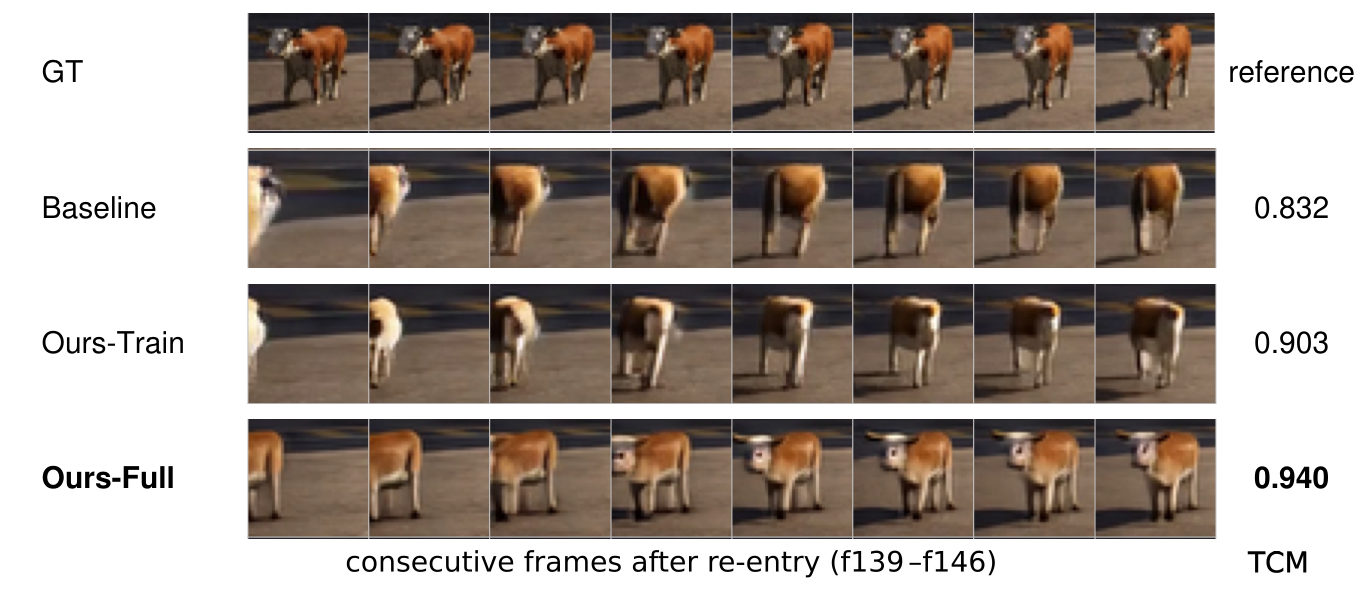}
\caption{\textbf{Training and sampling improve recovery.} Eight consecutive
post-entry frames compare GT, Baseline, Train, and Full on the cow validation
example. The corresponding TCM scores are listed beside each generated sequence.}
\label{fig:qualitative_temporal}
\end{figure}

\CausalResultsTable

\noindent\textbf{Dynamic-memory recovery.}
ReentryMem achieves strong overall recovery in Table~\ref{tab:main_results}.
Compared with the controlled Baseline, Full increases SC from $.8204$
to $.8378$ and TCM from $.9154$ to $.9318$, achieving the highest TCM
and second-highest SC. Full also surpasses the released world models
on both measures while maintaining a high reappearance rate.
Its GT-referenced DSC-style score of $.8750$ provides complementary
evidence of subject appearance consistency. Camera-motion gain remains
close to the target amplitude at $1.091$, showing that improved recovery
coexists with execution of the requested camera movement.
As discussed in Sec.~\ref{sec:evaluation}, whole-frame correspondence
and within-video consistency can remain high after an identity change,
which can produce different rankings under ObjCons and SubjCons.
Additional time-aligned foreground comparisons appear in
Appendix~\ref{app:foreground_reference}.

\begin{figure*}[t]
\centering
\includegraphics[width=\textwidth]{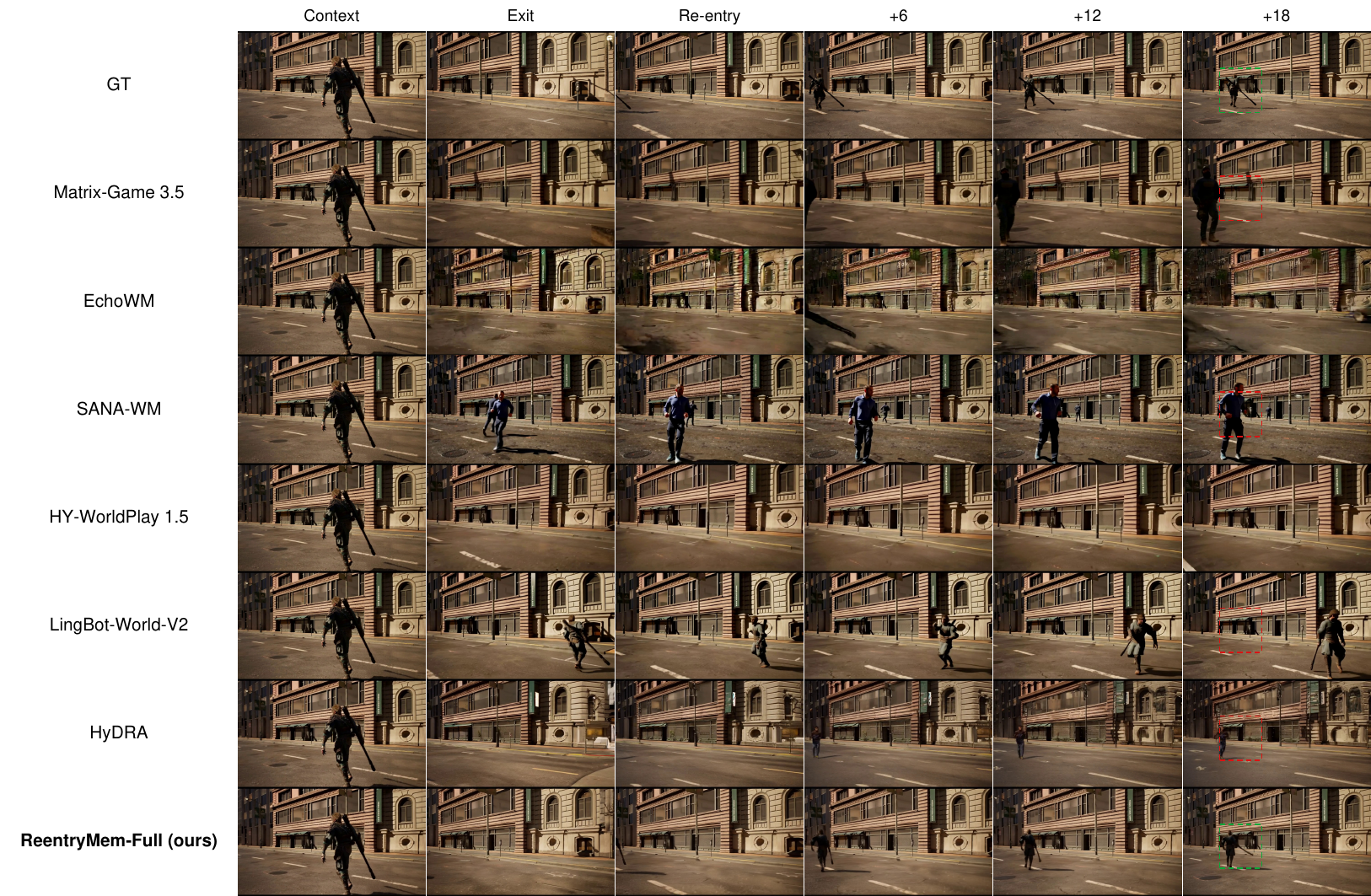}
\caption{\textbf{Subject identity after re-entry.} GT and generated
continuations for the staff-carrying character at matched times. Boxes
mark the GT subject region in the final column.
Additional comparisons appear in Appendix~\ref{app:visual_gallery}.}
\label{fig:qualitative_identity}
\label{fig:qualitative}
\end{figure*}

\noindent\textbf{Complementary effects of training and sampling.}
Entity-weighted training raises Rea-Score from $96.1\%$ to $99.2\%$ and
SC from $.8204$ to $.8380$. Applying localized sampling to the same
checkpoint further increases TCM from $.9231$ to $.9318$ while retaining
comparable SC at $.8378$. Localized re-noising introduces additional
stochastic updates to the entity region. These updates improve temporal
matching overall, while some continuations yield fewer valid post-entry
subject frames and fall below the five-frame reappearance criterion,
reducing Rea-Score from $99.2\%$ to $97.2\%$. The TCM gain also persists
on matched scenes with valid measurements under both samplers. Together,
these results show that training strengthens entity reappearance and
identity recovery, while localized sampling further improves post-re-entry
temporal matching.
Figure~\ref{fig:qualitative_temporal} illustrates these complementary
effects over eight consecutive frames. For this example, TCM increases
from $.832$ (Baseline) to $.903$ (Train) and $.940$ (Full), reflecting
the observed progression in temporal recovery.
The corresponding lag-similarity profile is provided in
Appendix~\ref{app:temporal_frames}.

\noindent\textbf{Causal attention.}
The improvements persist under block-causal training and generation
with joint target denoising. Train improves recovery over the matched
Baseline, and localized sampling provides further gains. Full increases
SC from $.7924$ to $.8413$ and TCM from $.8506$ to $.9116$, while raising
Rea-Score from $91.7\%$ to $97.2\%$ (Table~\ref{tab:causal_main}).
Appendix~\ref{app:causal_extension} gives the attention layout,
training settings, complete metrics, and examples.

\subsection{Qualitative Results}
\label{sec:qualitative_results}

\noindent\textbf{Single-entity re-entry.}
Figure~\ref{fig:qualitative_identity} compares ReentryMem-Full with
Matrix-Game 3.5, EchoWM, SANA-WM, HY-WorldPlay 1.5, LingBot-World-V2,
and HyDRA on the same exit-and-return case. Failure modes across these
methods include incomplete camera movement, missing or altered subjects
after re-entry, and inconsistent subject motion. EchoWM and HY-WorldPlay
fail to recover the subject in the displayed return frames, while SANA-WM
replaces it with a person in blue clothing. ReentryMem-Full continues the
requested camera movement and the subject's motion after re-entry,
preserving the character's distinctive silhouette, dark outfit, and staff.
Additional examples and Baseline--Train--Full comparisons appear in
Appendix~\ref{app:visual_gallery}.

\begin{figure}[!tbp]
\centering
\setlength{\abovecaptionskip}{3pt}
\includegraphics[width=.95\linewidth]{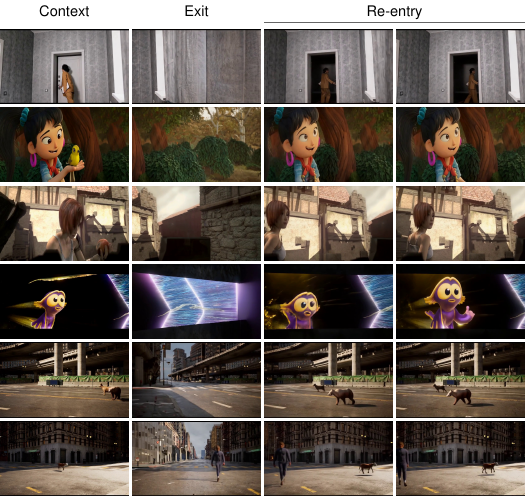}
\caption{\textbf{ReentryMem-Full across varied scenes.}}
\label{fig:broader_qualitative}
\end{figure}

\noindent\textbf{Multiple entities.}
The expanded-data checkpoint recovers several entities together after the
camera returns (Figure~\ref{fig:broader_qualitative}, last two rows).
Training includes both single- and multi-entity videos.
Each entity is localized separately.
Additional examples appear in Appendix~\ref{app:visual_gallery}.

\begin{samepage}
\noindent\textbf{Interaction.}
Interaction examples include opening a door and exchanging an object at a
market (Figure~\ref{fig:broader_qualitative}, first three rows).
Additional examples appear in Appendix~\ref{app:visual_gallery}.

\end{samepage}

\begin{samepage}
\noindent\textbf{Changing background.}
Figure~\ref{fig:broader_qualitative} (fourth row) shows the original
checkpoint recovering the foreground character as background lighting and
appearance change. Additional examples appear in
Appendix~\ref{app:visual_gallery}.

\end{samepage}

\subsection{Ablations and Backbone Transfer}
\label{sec:ablations}

\noindent\textbf{Self-localized supervision.}
Self-localized regions provide effective supervision, with SC comparable
to externally supplied masks. SC reaches $.8388$, compared with $.8379$
for GT masks and $.8380$ for SAM2 masks~\citep{ravi2025sam}
(Table~\ref{tab:ablations}). Scrambling regions while preserving their
area reduces SC to $.8274$ ($p=2.4\times10^{-4}$ on 176 paired scenes),
supporting spatial alignment. The internal readout also updates regions
during denoising without intermediate RGB decoding or segmentation calls.
Appendix~\ref{app:sam2_comparison} details this control.

\begin{table}[!htbp]
\centering
\setlength{\abovecaptionskip}{4pt}
\begingroup
\centering
\caption{\textbf{Training-region controls.} Scrambled regions retain the selected area while changing its location. The GT-mask row provides a spatial-supervision reference.}
\label{tab:ablations}
\small
\setlength{\tabcolsep}{3pt}
\begin{tabular*}{\linewidth}{@{\extracolsep{\fill}}lrrr@{}}
\toprule
Region & Rea (\%)$\uparrow$ & SC$\uparrow$ & TCM$\uparrow$ \\
\midrule
None & 96.1 & .8186 & .9120 \\
Scrambled & 98.3 & .8274 & .9162 \\
Self-localized & 98.9 & \textbf{.8388} & .9193 \\
GT mask & 98.9 & .8379 & .9239 \\
SAM2 masks & 98.9 & .8380 & \textbf{.9266} \\
\bottomrule
\end{tabular*}
\par
\endgroup
\end{table}

\begin{samepage}
\noindent\textbf{Selective sampling correction.}
Localized correction improves temporal matching while retaining
the full-frame fidelity of Train.
TCM rises from $.9193$ for Train to $.9300$ for Full, while LPIPS and SSIM
remain nearly unchanged (Table~\ref{tab:sampling_controls}). Compared
with direct uniform overshooting on Baseline at $c=4$, Full reduces LPIPS
from $.3391$ to $.3109$ and increases SSIM from $.4431$ to $.4658$, with
higher mean SC. Matched protocol and analysis appear in
Appendix~\ref{app:direct_overshooting}.

\end{samepage}

\begin{table}[!htbp]
\centering
\setlength{\abovecaptionskip}{4pt}
\begingroup
\centering
\caption{\textbf{Training and sampling controls.} Same 180 scenes and seed 42. LPIPS averages all 76 frames equally.}
\label{tab:sampling_controls}
\small
\setlength{\tabcolsep}{2.5pt}
\begin{tabular*}{\linewidth}{@{\extracolsep{\fill}}lrrrr@{}}
\toprule
Method & SC$\uparrow$ & TCM$\uparrow$ & LPIPS$\downarrow$ & SSIM$\uparrow$ \\
\midrule
Baseline & .8186 & .9120 & .3167 & .4593 \\
+ uniform, $c=2$ & .8372 & .9318 & .3299 & .4491 \\
+ uniform, $c=4$ & .8381 & .9334 & .3391 & .4431 \\
ReentryMem-Train & .8388 & .9193 & .3108 & .4659 \\
\textbf{ReentryMem-Full} & .8440 & .9300 & .3109 & .4658 \\
\bottomrule
\end{tabular*}
\par
\endgroup
\end{table}

\noindent\textbf{Transfer to a second backbone.}
The benefits of entity-weighted training and localized sampling extend
to a second video backbone. On LTX-2.5, we recalibrate the entity-region
readout while retaining the same objective and sampling procedure.
Training raises SC from $.7134$ to $.7397$, and Full further reaches
SC $=.7409$ and TCM $=.9018$ (Table~\ref{tab:backbone_transfer}).
Training contributes most of the improvement in SC, while sampling
further increases TCM on both backbones. The shared trend supports
transferring the two components together across different pretrained
video generators. Complete results and calibration details are provided
in Appendix~\ref{app:inference_and_transfer}.

\newpage
\begin{table}[!htbp]
\centering
\setlength{\abovecaptionskip}{4pt}
\begingroup
\centering
\caption{\textbf{Backbone transfer.} Backbones share the objective and sampler, with separate region calibrations.}
\label{tab:backbone_transfer}
\small
\setlength{\tabcolsep}{3pt}
\begin{tabular*}{\linewidth}{@{\extracolsep{\fill}}lrrrr@{}}
\toprule
 & \multicolumn{2}{c}{Wan2.2} & \multicolumn{2}{c}{LTX-2.5} \\ \cmidrule(lr){2-3}\cmidrule(lr){4-5} Method & SC & TCM & SC & TCM \\
\midrule
Baseline & .8186 & .9120 & .7134 & .8866 \\
Train & .8388 & .9193 & .7397 & .8919 \\
Full & \textbf{.8440} & \textbf{.9300} & \textbf{.7409} & \textbf{.9018} \\
\bottomrule
\end{tabular*}
\par
\endgroup
\end{table}

\FloatBarrier
\section{Conclusion}
\label{sec:conclusion}

We presented ReentryMem, a self-localized framework for dynamic entity
re-entry in video world models. The framework reads entity regions
directly from noisy video latents through text cross-attention and uses
the same localization mechanism for entity-weighted training and
localized sampling correction. The readout can be updated during
denoising without intermediate RGB decoding or external segmentation.
Our phase-aware evaluation separates reappearance, identity consistency,
and post-re-entry temporal stability. Experiments on two video backbones
show that entity-focused training strengthens identity recovery, while
localized sampling further improves temporal matching with little change
in full-frame fidelity. The gains persist under block-causal attention,
and qualitative results illustrate applicability to multiple entities,
scene interactions, and changing backgrounds. Together, these findings
demonstrate how model-internal localization can support more reliable
entity recovery without additional memory modules or architectural
modifications.

\endgroup

\section*{LLM Usage Statement}
We used ChatGPT to polish the wording and grammar of author-written manuscript text, including the related work section, to help format existing references, and to refine existing author-written code. The authors take full responsibility for the content of this paper.
\par

\clearpage
\pdfbookmark[1]{References}{refs}
\begingroup
\small
\linespread{0.975}\selectfont
\hyphenation{HandiVid Acceleration Shaohao}
\interlinepenalty=10000
\bibliographystyle{reentrymem}
\bibliography{references,models}
\endgroup
\clearpage
\pdfbookmark[1]{Appendices}{appendices}
\appendix
\setlength{\textfloatsep}{10pt plus 2pt minus 2pt}
\setlength{\floatsep}{8pt plus 2pt minus 2pt}
\setlength{\dbltextfloatsep}{10pt plus 2pt minus 2pt}
\setlength{\dblfloatsep}{8pt plus 2pt minus 2pt}
\setlength{\intextsep}{8pt plus 2pt minus 2pt}
\setcounter{topnumber}{3}
\setcounter{bottomnumber}{2}
\setcounter{totalnumber}{5}
\setcounter{dbltopnumber}{2}
\renewcommand{\topfraction}{.95}
\renewcommand{\bottomfraction}{.85}
\renewcommand{\textfraction}{.05}
\renewcommand{\floatpagefraction}{.70}
\renewcommand{\dbltopfraction}{.95}
\renewcommand{\dblfloatpagefraction}{.70}
\raggedbottom
\startcontents[appendices]
\section*{Appendices}
These appendices provide the evaluation protocols, implementation details,
and additional evidence for ReentryMem. We specify entity-region calibration,
training and sampling settings, then present controlled analyses and further
quantitative and qualitative results.
\section*{Appendix Contents}
{\small\printcontents[appendices]{}{1}{\setcounter{tocdepth}{2}}}

\section*{Ethics Statement}
This work studies evaluation and training methods for long-horizon dynamic
memory in video world models. The study involves no human subjects and
collects no personal data. Our quantitative experiments use publicly
released models and benchmark data.

\section{Additional Analysis of Dynamic-Memory Evaluation}
\label{app:evaluation}
\setcounter{figure}{0}
\renewcommand{\thefigure}{A\arabic{figure}}
\setcounter{table}{0}
\renewcommand{\thetable}{A\arabic{table}}

\subsection{Evaluation Protocol and Metric Implementation}
\label{app:evaluation_protocol}

\noindent \textbf{Validity sets.}
The three dynamic-memory axes use different validity sets by construction.
Reappearance Rate (Rea-Score) is computed over all evaluated scenes.
For scene $i$, we define
\begin{equation}
r_i = \mathbbm{1}\!\left[n_G^{(i)} \geq 5\right],
\qquad
\mathrm{Rea-Score} = \frac{1}{N}\sum_{i=1}^{N} r_i ,
\label{eq:app_rr}
\end{equation}
where $n_G^{(i)}$ is the number of valid generated-subject frames after the
ground-truth re-entry boundary.

Subject Consistency (SC) is defined only on scenes with a valid reappearance,
$n_G\geq5$, since instance identity is undefined when no subject returns.
Let $\mathbf f_G$ and $\mathbf f_T$ denote the aggregated foreground
descriptors of the generated and target post-entry segments. We compute
\begin{equation}
\mathrm{SC}
=
\cos(\mathbf f_G,\mathbf f_T).
\label{eq:app_sc}
\end{equation}

Temporal Consistency Match (TCM) is not conditioned on reappearance.
For any sequence $X$, we first define descriptor-level temporal consistency
over lags $\ell=1,\ldots,L$ as
\begin{equation}
C(X)
=
\frac{1}{L}
\sum_{\ell=1}^{L}
\frac{1}{|\mathcal P_\ell|}
\sum_{(t,t+\ell)\in\mathcal P_\ell}
\cos(\mathbf f_t,\mathbf f_{t+\ell}),
\qquad L=8,
\label{eq:app_temporal_consistency}
\end{equation}
where $\mathcal P_\ell$ is the set of valid frame pairs at lag $\ell$.
We then compare generated and target temporal stability through
\begin{equation}
\mathrm{TCM}
=
\frac{\min(C(G),C(T))}
{\max(C(G),C(T))}.
\label{eq:app_tcm}
\end{equation}
TCM is computed over all scenes for which temporal consistency can be
estimated, regardless of whether the subject satisfies the SC reappearance
criterion.

For the SC--TCM complementarity analyses in
Sec.~\ref{app:metric_validation}, we restrict both quantities to the shared
$n_G\geq5$ subset so that every comparison is paired on exactly the same
scenes. This paired-analysis subset does not change the definition of TCM used
in the main quantitative tables.

\noindent \textbf{Frozen subject recovery.}
Generated-subject regions are obtained using the same frozen
tracking--redetection pipeline for every method.
Tracking is initialized from the last conditioning frame with an available
ground-truth subject mask and proceeds frame by frame; after tracking failure,
SAM-3~\citep{carion2026sam} re-detects the subject from its semantic concept.
Appearance descriptors are used only to associate candidate detections and are
not used to decide whether a subject exists.
This separation prevents identity errors from being converted into
reappearance failures.

\noindent \textbf{Foreground descriptors.}
SC and TCM use a frozen DINOv3 ViT-B/16 encoder~\citep{simeoni2025dinov3}.
For each valid subject mask, we crop its bounding box with a 10\% margin,
replace the crop background by the crop mean, resize the input to $224\times224$,
and average foreground patch tokens whose foreground occupancy exceeds 0.15.
Masks smaller than $10^{-4}$ of the image area are discarded.
For SC, frame descriptors are averaged before the final cosine similarity is
computed.
For temporal consistency, all valid foreground descriptors are retained and
evaluated over lags $1$--$8$.

Multiple lags improve sensitivity to temporal discontinuity.
Short lags can miss isolated breaks, whereas lags up to eight increase sensitivity to one or two such events before saturation on heavily fragmented sequences.

\noindent \textbf{Why TCM uses a ratio.}
Raw temporal consistency $C(X)$ is not monotonic with quality.
For example, repeating a single frame produces $C(X)=1$ even when the
ground-truth sequence exhibits meaningful motion.
TCM therefore penalizes deviations in both directions:
a generated subject that is either more static or more variable than the
target receives a lower score.

\subsection{Additional Failure Cases of Existing Metrics}
\label{app:metric_limitations}

\begin{figure*}[t]
    \centering
    \includegraphics[width=\textwidth]{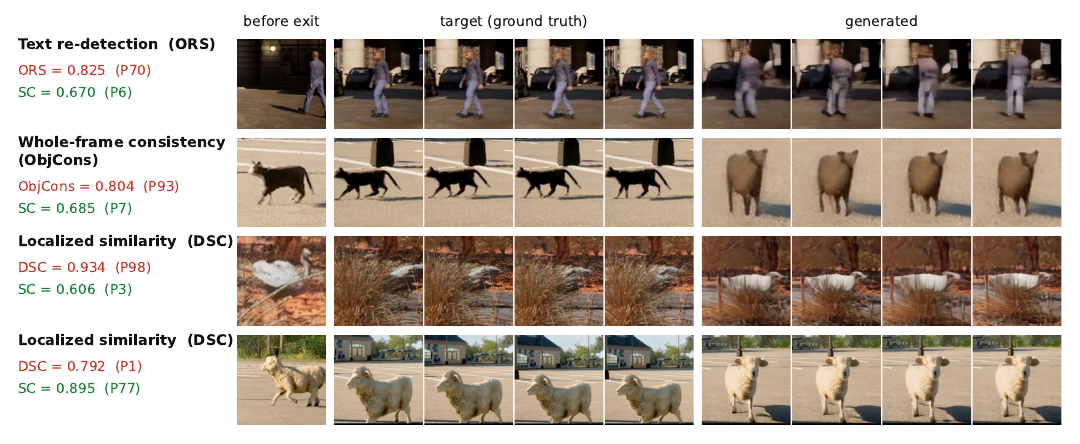}
    \caption{
    \textbf{Additional examples of metric disagreement.}
    High ORS or ObjCons can coexist with poor Subject Consistency (SC), while
    localized DSC can disagree with SC in either direction.
    These scenes reproduce the main paper's failure mechanisms.
    }
    \label{fig:metric_limitations_supp}
\end{figure*}

Fig.~\ref{fig:metric_limitations_supp} provides additional examples of the
metric disagreements discussed in Sec.~\ref{sec:evaluation}.
The same qualitative behavior appears across different subjects and scenes:
text re-detection and whole-frame consistency can remain high despite poor
subject consistency, while localized similarity can disagree with SC in
either direction.

The four examples in Fig.~\ref{fig:metric_limitations_supp} instantiate
different failure mechanisms.
In the first case, ORS remains high because text-conditioned re-detection asks
whether an object matching the description is present, rather than whether the
same instance returns.
In the second, stable background regions dominate whole-frame correspondence
despite a foreground subject mismatch.
In the third, high localized similarity does not guarantee that the recovered
instance is correct.
In the final example, localization error lowers the region-based score despite correct subject appearance.

\subsection{Foreground Reference Metrics}
\label{app:foreground_reference}
Table~\ref{tab:foreground_complete} supplements the dynamic-memory measures
with foreground comparisons at matching GT locations and timestamps.
Both Train and Full improve FG-PSNR and FG-CLIP over Baseline across the
generated segment and after re-entry.
We compare the 76 generated frames at zero-based indices $77$--$152$
with target frames $0$--$75$. Let $G_t$ and $T_t$ be the generated and
target RGB frames, and let $M_t$ be the binary GT foreground mask.
For an evaluation interval $R$, define
\begin{equation}
\begin{aligned}
E_R&=\frac{\sum_{t\in R}\sum_{p\in M_t}\|G_t(p)-T_t(p)\|_2^2}
{3\sum_{t\in R}|M_t|},\\
\mathrm{FG\text{-}PSNR}&=10\log_{10}\frac{255^2}{E_R}.
\end{aligned}
\end{equation}
The GT mask fixes evaluated pixels across methods. The post-entry interval starts at annotated GT re-entry.

FG-CLIP applies the GT bounding box to both frames at each timestamp and
averages their CLIP ViT-B/32~\citep{radford2021learning} cosine similarities. Crops include pixels
inside the box, with the standard CLIP preprocessing; there is no
independent recentering of the generated subject. Boxes smaller than eight
pixels in either dimension are omitted from the CLIP measurement.
The score therefore compares visual content at the target location and
time. Means are first computed per scene and then across seeds 42 and 43.

\begin{table}[t]
\centering\small\setlength{\tabcolsep}{3pt}
\caption{\textbf{Foreground agreement with GT.} All denotes the generated
segment; Return denotes the post-entry interval. Two-seed means on 180 scenes.}
\label{tab:foreground_complete}
\begin{tabular*}{\linewidth}{@{\extracolsep{\fill}}lrrrr@{}}
\toprule
& \multicolumn{2}{c}{FG-PSNR $\uparrow$} & \multicolumn{2}{c}{FG-CLIP $\uparrow$}\\
\cmidrule(lr){2-3}\cmidrule(lr){4-5}
Method & All & Return & All & Return\\
\midrule
Baseline & 12.01 & 10.98 & 0.8602 & 0.8168 \\
Train & 12.14 & 11.06 & 0.8672 & 0.8259 \\
Full & 12.16 & 11.07 & 0.8671 & 0.8253 \\
\bottomrule
\end{tabular*}
\end{table}

The DSC column in Table~\ref{tab:main_results} averages paired CLIP ViT-B/32
similarities of independently detected YOLOv11~\citep{khanam2024yolov11}
subject crops. This crop-based reproduction uses paired crops rather than
the all-pairs aggregation and ROI features of the public HyDRA evaluator.
Historical dense DSC values use a 77-frame tail; FG-PSNR and FG-CLIP use the
76-frame correspondence above. Each comparison uses a consistent protocol
across methods.

\subsection{Complementarity of Subject and Temporal Consistency}
\label{app:metric_validation}

SC compares recovered subject appearance, while TCM compares descriptor-level
temporal stability with GT. We examine their relationship using 1,373 samples
from eight controlled arms on the 180-scene main test subset, with both
metrics restricted to the shared $n_G\geq5$ subset.

\begin{figure}[t]
    \centering
    \includegraphics[width=\linewidth]{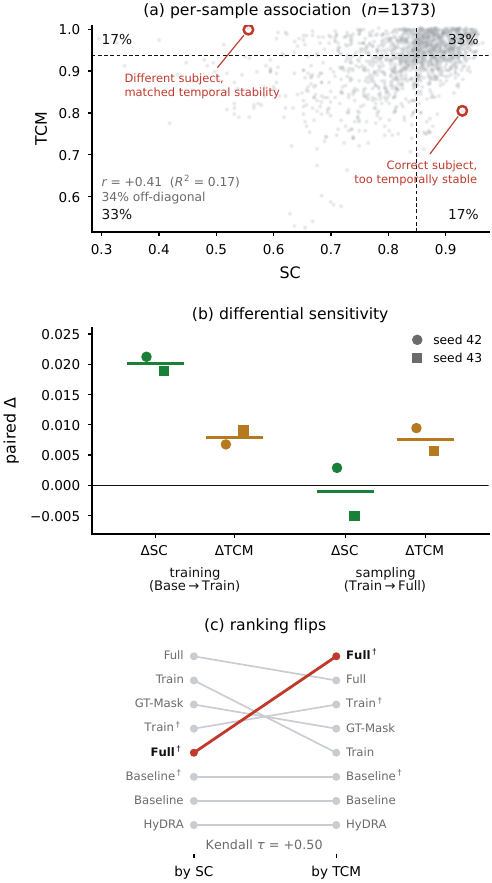}
    \caption{\textbf{Complementary dynamic-memory axes.}
    (a) SC--TCM association over 1,373 paired samples; 33.9\% lie in
    off-diagonal quadrants. (b) Training and sampling have different paired
    effects. (c) Five of eight arms change rank (Kendall $\tau=.50$).
    $\dagger$ marks seed 43; other controlled arms use seed 42.}
    \label{fig:sc_tcm_complementarity}
\end{figure}

\noindent \textbf{Sample-level association.}
Figure~\ref{fig:sc_tcm_complementarity}(a) shows a moderate descriptive
association (Pearson $r=.407$, Spearman $\rho=.427$). The 1,373 records
include repeated experimental configurations of the same scenes.
The correlation remains similar after removing arm-level means
($r=0.401$, $R^2=0.161$).
A median split further shows that 33.9\% of samples fall into the two
off-diagonal quadrants, with high SC and low TCM or vice versa.
One highlighted sequence recovers the wrong subject but nearly matches the
target temporal stability (SC $=.556$, TCM $=.999$), whereas another
preserves the subject but is overly static (SC $=.929$, TCM $=.805$).

\noindent \textbf{Differential sensitivity to controlled interventions.}\par\noindent
Fig.~\ref{fig:sc_tcm_complementarity}(b) and
Table~\ref{tab:sc_tcm_double_dissociation} show that the two metrics respond
differently to controlled changes.
Changing only the training objective from Baseline to ReentryMem-Train consistently
improves SC across both seeds, while the corresponding TCM changes are not
significant.
Adding region-localized sampling instead primarily affects TCM, with the same
positive direction across both seeds, while SC shows no reliable improvement.

\begin{table}[t]
\centering
\caption{
\textbf{Paired effects of training and sampling.} Training denotes Baseline to Train; sampling denotes Train to Full.
Both metrics are evaluated on the shared $n_G\geq5$ subset.
}
\label{tab:sc_tcm_double_dissociation}
\resizebox{\columnwidth}{!}{
\begin{tabular}{llcc}
\toprule
Intervention & Seed & $\Delta$SC & $\Delta$TCM \\
\midrule
Training
& 42 & \textbf{+.0212} ($p=3.5\times10^{-6}$) & +.0068 ($p=.39$) \\
& 43 & \textbf{+.0189} ($p=4.2\times10^{-5}$) & +.0091 ($p=.23$) \\
\midrule
Sampling
& 42 & +.0029 ($p=.75$) & \textbf{+.0094} ($p=8.3\times10^{-3}$) \\
& 43 & -.0050 ($p=.078$) & +.0057 ($p=.11$) \\
\bottomrule
\end{tabular}
}
\end{table}

\noindent \textbf{Method-level ranking changes.}
The distinction also affects method comparison.
As shown in Fig.~\ref{fig:sc_tcm_complementarity}(c), five of the eight
evaluated arms change rank between SC and TCM, with Kendall $\tau=0.50$.
ReentryMem-Full$^\dagger$ moves from fifth by SC to first by TCM.
Thus, reporting either axis alone can change the relative ordering of methods.

\section{Attention Analysis of Information Utilization}
\label{app:attention}

\setcounter{figure}{0}
\renewcommand{\thefigure}{B\arabic{figure}}
\setcounter{table}{0}
\renewcommand{\thetable}{B\arabic{table}}

\subsection{Attention Probe and Controls}
\label{app:B1_probe}

We probe whether generated video tokens retrieve historical subject information
from the observed conditioning segment.
Let $Q_{\mathrm{pre}}$ denote subject queries from generated frames before the
subject exits the scene, and let $K_{\mathrm{subj}}$ and $K_{\mathrm{bg}}$
denote subject and background keys in the conditioning segment.
We define
\begin{equation}
E_{\mathrm{pre}}
=
\log_2
\frac{
A(Q_{\mathrm{pre}},K_{\mathrm{subj}})/|K_{\mathrm{subj}}|
}{
A(Q_{\mathrm{pre}},K_{\mathrm{bg}})/|K_{\mathrm{bg}}|
},
\label{eq:B1_epre}
\end{equation}
where $A(Q,K)$ is the self-attention mass from query set $Q$ to key set $K$.
The cardinality normalization is necessary because subject keys occupy only a
small fraction of the conditioning segment.
Thus, $E_{\mathrm{pre}}=0$ denotes equal attention density on subject and
background keys, while $E_{\mathrm{pre}}=1$ denotes twice the density on
historical subject keys.

\noindent \textbf{Query and key localization.}
The two sides of the probe use different masks by design.
Conditioning-side keys are partitioned using the ground-truth subject mask,
which directly describes the observed video encoded into the pinned
conditioning latents.
Target-side queries, however, are selected using the frozen tracking--redetection pipeline described in
Appendix~\ref{app:evaluation_protocol} for that checkpoint's outputs.
Generated queries use the generated subject location, while conditioning
keys use the annotation of the observed prefix.

\noindent \textbf{Why pre-exit queries.}
The probe is non-circular because it uses frames before disappearance, where a
subject query can be defined for every checkpoint independently of eventual
re-entry success.
By contrast, a re-entry query exists only when the corresponding checkpoint
actually generates a recoverable subject.
We therefore use pre-exit queries for the primary analyses and retain re-entry
queries only as a control.
Attention extraction re-runs the sampler with the original generation seed and
uses a fixed regeneration-consistency check to reject mismatched reruns.

\subsection{Layer--Head Structure and Denoising Evolution}
\label{app:B2_structure}

We next examine where historical-subject retrieval is represented in the
transformer and how it evolves over denoising.
The final analysis covers all 30 layers, 24 heads per layer, and 50 denoising
steps for the 24 scenes shared by the Baseline and GT-mask checkpoints.

\begin{figure}[t]
    \centering
    \includegraphics[width=.79\linewidth]{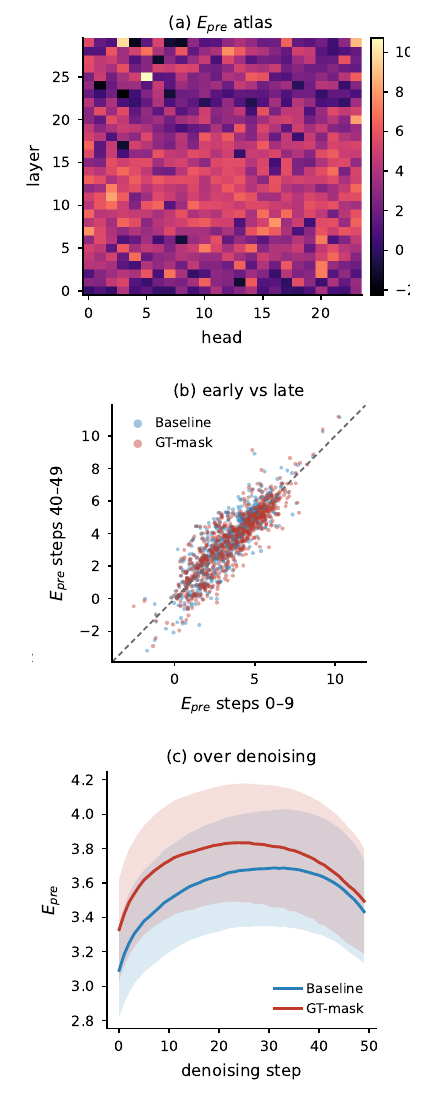}
    \caption{
    \textbf{Layer--head structure and denoising evolution of historical-subject
    retrieval.}
    \textbf{(a)} $E_{\mathrm{pre}}$ is concentrated in intermediate layers;
    the checkpoint-specific layer--head atlases are highly reproducible
    (Spearman $\rho=0.994$, $n=720$ units).
    \textbf{(b)} Early (steps 0--9) versus late (steps 40--49) retrieval for
    the same layer--head units.
    \textbf{(c)} Mean $E_{\mathrm{pre}}$ over denoising.
    Retrieval rises through the first half, peaks around steps 25--30, and declines; the GT-mask checkpoint stays above Baseline.
    }
    \label{fig:B1}
\end{figure}

As shown in Fig.~\ref{fig:B1}(a), $E_{\mathrm{pre}}$ is concentrated in
intermediate layers, approximately layers 10--18, while the earliest layer
shows little historical-subject enrichment.
The layer--head structure is highly reproducible across the two checkpoints:
their 30$\times$24 retrieval atlases have Spearman
$\rho=0.994$ over the 720 layer--head units.

The denoising evolution is non-monotonic.
Fig.~\ref{fig:B1}(b,c) shows that retrieval rises through the first half of
denoising, peaks around steps 25--30, and declines toward the end.
High-response layer--head units do not exhibit a uniform late-stage increase.
The GT-mask checkpoint nevertheless maintains higher mean
$E_{\mathrm{pre}}$ than the Baseline checkpoint throughout the 50-step
trajectory, consistent with the paired training-step analysis in
Sec.~\ref{app:B4_quality}.

Undefined ratios are omitted.

\subsection{Paired Checkpoint Comparison}
\label{app:B3_paired}

We next ask whether better subject recovery is accompanied by stronger
historical-subject retrieval when the scene and conditioning input are held
fixed.
The comparison uses the same scene set, conditioning-side key partition, and
probe definition, changing only the checkpoint.

\begin{figure}[t]
    \centering
    \includegraphics[width=.88\linewidth]{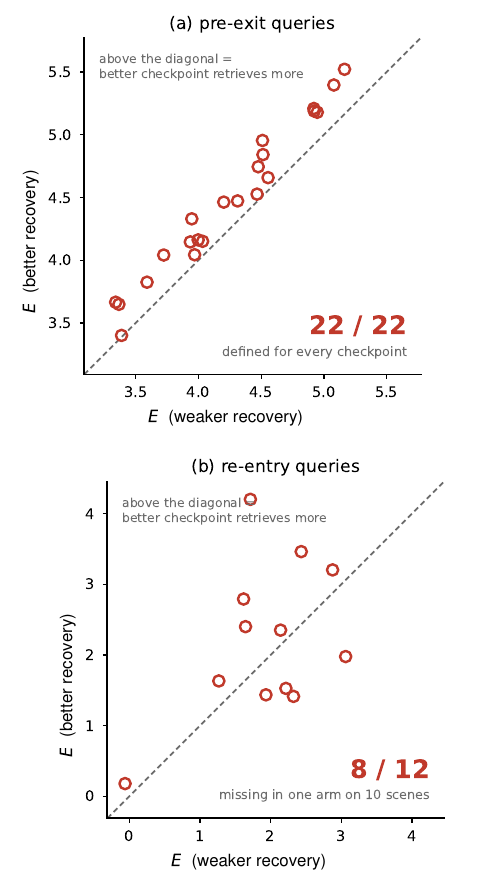}
    \caption{
    \textbf{Paired checkpoint comparison of entity-focused retrieval.}
    \textbf{(a)} Pre-exit queries are defined for every checkpoint, and the
    better-recovery checkpoint has higher $E_{\mathrm{pre}}$ in all 22 paired
    scenes.
    \textbf{(b)} Re-entry queries are jointly available in only 12 scenes;
    the better-recovery checkpoint is higher in 8, while 10 scenes are missing
    a valid query in one checkpoint.
    }
    \label{fig:B2}
\end{figure}

As shown in Fig.~\ref{fig:B2}(a), the better-recovery checkpoint has higher
pre-exit $E_{\mathrm{pre}}$ in all 22 paired scenes.
The re-entry-query control in Fig.~\ref{fig:B2}(b) is defined for both
checkpoints in only 12 scenes, because one checkpoint lacks a recoverable
re-entry subject in the remaining 10; among those 12 valid pairs, the
better-recovery checkpoint is higher in 8.
This motivates pre-exit queries for the primary comparison: re-entry queries exclude some failures under study.

\subsection{Attention Readout for Localization}
\label{app:B4_quality}
Across six matched training steps on 18 common scenes, entity supervision
increases mean retrieval enrichment by $.154$; all six checkpoint pairs
are positive ($p=.031$). Within-scene correlations between enrichment and
recovery vary across the tested checkpoints. We therefore use attention as
a spatial entity readout and evaluate the resulting regions through the
training and sampling ablations.

\subsection{Direct Attention Intervention}
\label{app:B5_intervention}

The analyses above show that self-attention exposes a meaningful learned
retrieval structure.
We next test whether that structure can serve as a direct control target.

\noindent \textbf{Inference-time steering.}
We explicitly bias context-key attention toward historical subject tokens
during inference.
Across the tested settings, direct steering does not provide a reliable
improvement in subject consistency and can degrade it, whereas dose-matched
random perturbations do not show the same systematic effect.

\begin{figure}[t]
\centering
\small
\begin{tabular}{ccc}
\toprule
Step & With bias & No bias\\
\midrule
500 & \textbf{.8209} & .8086\\
1000 & \textbf{.8351} & .8305\\
1250 & .8303 & \textbf{.8331}\\
1496 & .8204 & \textbf{.8388}\\
\bottomrule
\end{tabular}
\par\vspace{4pt}
\includegraphics[width=.88\linewidth]{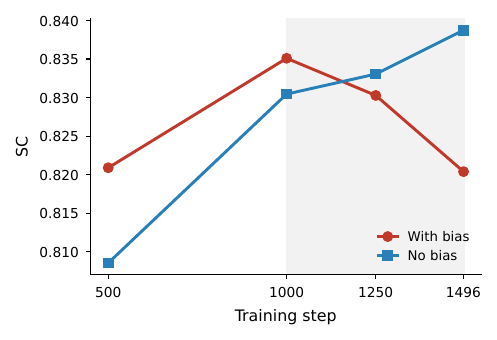}
\caption{\textbf{Explicit attention bias depends on the training budget.}
The table reports SC and the curve its evolution. The unbiased model performs better at the full budget.}
\label{fig:B4}
\end{figure}

\noindent \textbf{Training-time bias is budget-dependent.}
A matched training comparison reaches the same conclusion from a different
direction.
The explicitly biased model is better at short training budgets, but the
advantage disappears and reverses as optimization continues
(Fig.~\ref{fig:B4}).
The final method therefore does not explicitly bias self-attention.

These controls motivate the region-guided training and sampling described
in Sec.~\ref{sec:method}.

\section{Implementation Details of ReentryMem}
\label{app:method}
\setcounter{figure}{0}
\renewcommand{\thefigure}{C\arabic{figure}}
\setcounter{table}{0}
\renewcommand{\thetable}{C\arabic{table}}

\subsection{Ground-Truth Region Reference}
\label{app:C1_oracle}

Before deriving support from the model itself, we first test whether localized
generative supervision is useful at all.
The GT-mask reference in Table~\ref{tab:ablations} replaces the self-localized
support with the ground-truth subject region while keeping the remaining
training recipe fixed.
Relative to the no-entity-loss baseline, it improves subject consistency by
$+.0207$ under paired evaluation
($p=8.3\times10^{-5}$, $n=173$).
This motivates deriving regions from the model itself. The GT-mask
configuration provides a spatial-supervision reference under the
same controlled training recipe.

\subsection{Localizing Entity Regions}
\label{app:C2_support}

\noindent \textbf{Cross-attention readout.}
Let $\mathcal S$ denote the caption tokens referring to the target subject.
For video token $i$ and text cross-attention head $h$, we read
\begin{equation}
s_{i,h}
=
\sum_{j\in\mathcal S}
\operatorname{Attn}^{h}_{i,j}.
\label{eq:C_entity_text_attention}
\end{equation}
Attention is read without modification. The backbone and self-attention computation remain unchanged.

\noindent \textbf{One-time head calibration.}
We use 64 fixed clips and a camera-conditioned calibration checkpoint
after 500 updates. Alternating name-sorted clips form 32 selection and
32 validation examples. These clips are excluded from the 180-scene main
comparison.
For Wan, heads are ranked once using presence AUROC:
visible versus absent frames are separated by the peak of the segment-normalized
response, averaged over
$\sigma\in\{0.556,0.7,0.8\}$.
The 10 highest-ranked heads form the presence set
$\mathcal H_p$, while the 80 highest-ranked heads form the shape set
$\mathcal H_g$; the presence set is therefore a subset of the shape set.
After this one-time calibration, both head sets are frozen for all Wan
training, inference, and evaluation runs.
No head selection is performed per scene or per experimental arm.
For LTX-2.5, we repeat the calibration for that backbone and use a stricter
per-frame average-precision ranking for the shape heads
(Appendix~\ref{app:inference_and_transfer}).

We form two pooled fields,
\begin{equation}
p_i
=
\frac{1}{|\mathcal H_p|}
\sum_{h\in\mathcal H_p}s_{i,h},
\qquad
g_i
=
\frac{1}{|\mathcal H_g|}
\sum_{h\in\mathcal H_g}s_{i,h},
\label{eq:C_presence_shape}
\end{equation}
where $p$ determines whether reliable subject evidence is present and $g$
determines where it is located.
The separation is necessary because the spatial field retains a maximum even
when the subject is absent.

\noindent \textbf{Presence extraction.}
We apply one z-score normalization over the entire generated segment,
\begin{equation}
z
=
\frac{p-\mu_{\mathrm{seg}}}
{\sigma_{\mathrm{seg}}+10^{-12}},
\label{eq:C_segment_zscore}
\end{equation}
then take the spatial maximum in each frame, apply a three-frame temporal
median filter, and declare the subject present when the filtered peak exceeds
$\tau=8.3$.
Frames below the threshold receive zero support.

\noindent \textbf{Shape extraction.}
For each present frame, let $g_{\max}$ and $g_{\min}$ denote the maximum and
minimum of the shape field.
We threshold at
\begin{equation}
g
\geq
g_{\min}
+
0.25\,(g_{\max}-g_{\min}),
\label{eq:C_shape_threshold}
\end{equation}
retain the connected component containing the peak, dilate it by one token,
and expand the token mask to latent resolution.
We use a binary mask, $m\in\{0,1\}$.
Conditioning frames always receive zero support because they correspond to
re-pinned observed video.

\subsection{Noise-Dependent Support Readout}
\label{app:C3_noise}

Training-time support readout and inference-time correction use two separately
calibrated noise thresholds:
\begin{equation}
\sigma_{\mathrm{read}}^{\max}=0.8,
\qquad
\sigma_{\mathrm{samp}}^{\max}=0.92.
\label{eq:C_sigma_gates}
\end{equation}

\noindent \textbf{Training read cap.}
The support heads are calibrated only at
$\sigma\in\{0.556,0.7,0.8\}$.
For a training sample drawn at $\sigma>0.8$, we construct an auxiliary copy at
\begin{equation}
\sigma_{\mathrm{read}}
=
\min(\sigma,0.8)
\label{eq:C_train_read_sigma}
\end{equation}
solely for support extraction.
The auxiliary copy reuses the same noise tensor as the original training
sample, leaves conditioning frames clean, and reads the unmodified
cross-attention.
The loss uses the original $\sigma$, preserving the training noise distribution.

\begin{figure}[t]
    \centering
    \includegraphics[width=\linewidth]{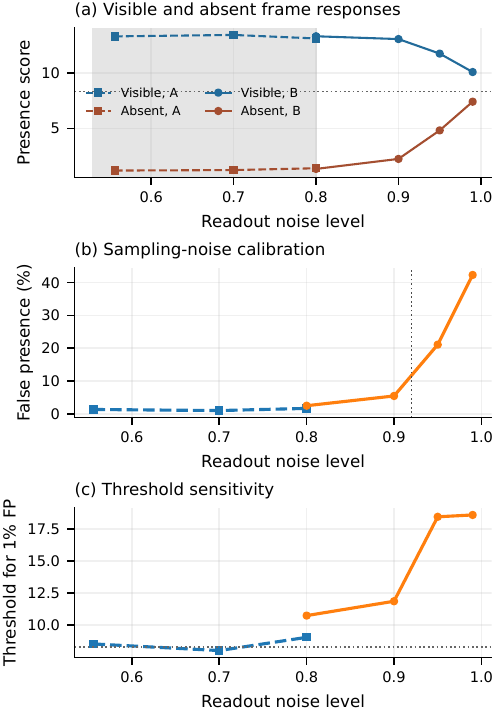}
    \caption{
    \textbf{Noise-dependent calibration.} Dashed and solid curves denote calibration checkpoints A and B, respectively.
    \textbf{(a)} Presence-score separation between visible and absent frames.
    The shaded region marks the calibrated training read range
    ($\sigma\leq0.8$).
    \textbf{(b)} False presence on absent frames remains low below the
    separately calibrated sampling gate at $\sigma=0.92$ and rises sharply
    above it.
    \textbf{(c)} The threshold required to maintain 1\% false presence also
    increases rapidly at high noise. We use $\tau=8.3$.
    }
    \label{fig:C2}
\end{figure}

\noindent \textbf{Inference correction gate.}
The inference correction gate is calibrated separately from the training read
cap.
As shown in Fig.~\ref{fig:C2}, false presence remains low through the
intermediate-noise regime but increases sharply above approximately
$\sigma=0.92$.
We therefore disable localized correction for
$\sigma>\sigma_{\mathrm{samp}}^{\max}=0.92$.
Under the 50-step schedule, this gate permits correction on 34 steps and
covers 67.7\% of the available injection energy, compared with 22 steps and
41.7\% at a 0.8 gate.

Table~\ref{tab:C2} gives similar endpoint metrics for the two tested gates.
The 0.92 setting exposes a larger correction budget while retaining the
separate training read cap of 0.8.

\begin{table}[t]
\centering
\caption{
\textbf{Sensitivity to the inference correction gate.}
Both settings share the checkpoint, sampler, and correction strength.
}
\label{tab:C2}
\begin{tabular}{lccc}
\toprule
Inference gate & Rea-Score $\uparrow$ & SC $\uparrow$ & TCM $\uparrow$ \\
\midrule
$\sigma\leq0.80$ & 97.5 & .8380 & .9313 \\
$\sigma\leq0.92$ (main) & 97.2 & .8378 & .9318 \\
\bottomrule
\end{tabular}
\end{table}

\begin{figure}[t]
    \centering
    \includegraphics[width=\linewidth]{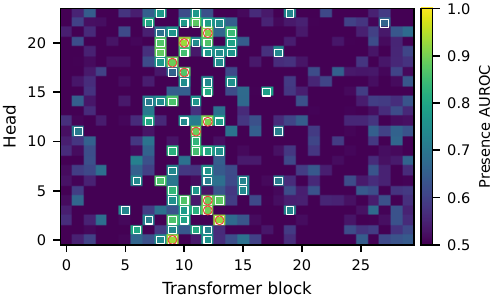}
    \caption{
    \textbf{Per-head subject-presence calibration.}
    Presence AUROC is averaged over 64 calibration clips at
    $\sigma\in\{0.556,0.7,0.8\}$. Red circles mark the 10 presence heads; white squares mark the 80-head shape pool for Wan.
    }
    \label{fig:C3}
\end{figure}

Fig.~\ref{fig:C3} shows the per-head presence AUROC
used by the one-time calibration and highlights the 10 presence heads and
80 shape heads.

\subsection{Entity-Weighted Training}
\label{app:C4_training}

Write $u_i=(\epsilon-x_0)_i$ for the flow-matching target and
$r_i=v_{\theta,i}(x_\sigma,\sigma,y)-u_i$ for its residual. The objective in
Sec.~\ref{sec:entity_training} can be written as
\begin{equation}
\mathcal L
=\underbrace{\frac{1}{N}\sum_i r_i^2}_{\mathcal L_{\mathrm{FM}}}
+\alpha\underbrace{\frac{1}{N}\sum_i \bar m_i r_i^2}_{\mathcal L_{\mathrm{entity}}},
\qquad \alpha=1,
\label{eq:C_entity_loss}
\end{equation}
where $\bar m$ is extracted without gradients and broadcast across latent
channels. Both terms use the number of generated latent elements $N$ as
their denominator. Selected elements therefore receive weight 2; other
generated elements retain weight 1. Region area does not change the
per-element multiplier. An empty region yields the standard objective.
For multiple specified entities, we average the additional terms over
their independently extracted regions.

All controlled Wan experiments optimize only the self-attention and
cross-attention modules; the remaining backbone parameters are frozen.
Unless specified in the weight-sensitivity study, entity-weighted variants
use $\alpha=1$ and Baseline uses $\alpha=0$.
Table~\ref{tab:C1} gives the complete optimization configuration.

\begin{table}[t]
\centering
\caption{\textbf{Controlled Wan training configuration.}}
\label{tab:C1}
\small\setlength{\tabcolsep}{3pt}
\begin{tabular}{ll}
\toprule
Setting & Value \\
\midrule
Backbone & Wan2.2-TI2V-5B \\
Trainable modules & self-attention, cross-attention \\
Training clips & 7,976 \\
Global batch size & 32 \\
Steps / epochs & 1,496 / 6.0 \\
Optimizer & AdamW \\
Learning rate & $5\times10^{-5}$ \\
Scheduler & constant with warm-up \\
Warm-up & 20 steps \\
Weight decay & $10^{-3}$ \\
Gradient clipping & 1.0 \\
Entity-loss weight $\alpha$ & 1.0 \\
Checkpoint interval & 250 steps \\
Camera control & enabled \\
\bottomrule
\end{tabular}
\end{table}

\subsection{Localized Sampling Correction}
\label{app:C5_sampling}

For a base Euler step from $\sigma_k$ to $\sigma_{k+1}$, we define a
token-dependent overshoot level
\begin{equation}
\sigma_o
=
\sigma_{k+1}
-
c\,m\,(\sigma_k-\sigma_{k+1}),
\label{eq:C_overshoot_sigma}
\end{equation}
clipped at zero.
With a binary mask, $m=1$ applies the full localized correction
and $m=0$ leaves the token on the base trajectory.
The formulation also naturally admits fractional support.

We first advance the state to
\begin{equation}
x_o
=
x_k+
\hat v_\theta(x_k,\sigma_k,y)
(\sigma_o-\sigma_k),
\label{eq:C_overshoot_state}
\end{equation}
then re-noise to the target marginal at $\sigma_{k+1}$ with
\begin{equation}
a
=
\frac{1-\sigma_{k+1}}{1-\sigma_o},
\qquad
b
=
\sqrt{
\max\!\left(
\sigma_{k+1}^2-(a\sigma_o)^2,
0
\right)
},
\label{eq:C_renoise_coeff}
\end{equation}
and
\begin{equation}
x_{k+1}
=
a\,x_o+b\,\xi,
\qquad
\xi\sim\mathcal N(0,I).
\label{eq:C_renoise}
\end{equation}

The coefficients follow by matching the signal scale and noise variance of
the rectified-flow interpolation. Under the ideal interpolation model,
$x_o=(1-\sigma_o)x_0+\sigma_o\epsilon$. With an independent Gaussian
draw $\xi$, the rescaled and re-noised state has the scheduled coefficients
when
\begin{equation}
a(1-\sigma_o)=1-\sigma_{k+1},
\qquad
(a\sigma_o)^2+b^2=\sigma_{k+1}^2.
\label{eq:moment_match}
\end{equation}
Solving these equalities yields Eq.~\ref{eq:C_renoise_coeff}.

When $m=0$, the construction reduces to the base Euler trajectory.
We set $m=0$ on background, absent frames, observed tokens, and steps above $\sigma_{\mathrm{samp}}^{\max}=0.92$.
Observed latents are re-pinned after each update.

The overshoot-and-re-noise update and spatial attention modulation follow
AMO~\citep{hu2025amo}. ReentryMem supplies calibrated video-entity support
that separates presence from shape, returns empty support on predicted
absence frames, and applies a separately calibrated noise gate. The same
entity-region procedure supplies the training weights.
The final sampler uses $c=8$, 50 sampling steps, sigma shift 5.0, CFG 5.0,
and $\sigma_{\mathrm{samp}}^{\max}=0.92$.
ReentryMem-Train and ReentryMem-Full use identical trained weights and differ only in the
sampler.

\subsection{Computational Cost}
\label{app:C6_cost}

The self-localized training support requires one auxiliary model forward for
support readout and increases measured training time by approximately 12\%.
ReentryMem-Train introduces no inference-time modification.
ReentryMem-Full requires no additional model evaluation during inference because the
support is read from attention already produced by the sampler's forward pass.

\begin{table}[t]
\centering
\small\setlength{\tabcolsep}{3pt}
\caption{\textbf{Computational cost of the proposed components.}}
\label{tab:C3}
\begin{tabular}{ll}
\toprule
Setting & Additional cost \\
\midrule
Entity-aware training & $\sim$12\% wall-clock training time \\
ReentryMem-Train inference & none \\
ReentryMem-Full inference & no additional model forward \\
\bottomrule
\end{tabular}
\end{table}

Region readout adds attention-processing work while preserving the number
of inference-time denoiser evaluations and the backbone architecture.

\section{Experimental Protocols and Reproducibility}
\label{app:protocols}
\setcounter{figure}{0}
\renewcommand{\thefigure}{D\arabic{figure}}
\setcounter{table}{0}
\renewcommand{\thetable}{D\arabic{table}}

\subsection{Training and Reproduction Conventions}
\label{app:D1_conventions}

The complete optimization configuration of our controlled Wan experiments is
reported in Table~\ref{tab:C1}. HyDRA follows a different training recipe and camera
pathway, and is therefore treated as a reproduced reference rather than as a
one-factor ablation of our controlled Baseline.
Table~\ref{tab:D1} summarizes the differences relevant to reproduction.

\begin{table}[t]
\centering
\caption{
\textbf{Training conventions for our controlled Wan configurations and the
HyDRA reproduction.}
}
\label{tab:D1}
\footnotesize
\setlength{\tabcolsep}{3pt}
\begin{tabular}{@{}p{.24\linewidth}p{.30\linewidth}p{.38\linewidth}@{}}
\toprule
Setting & Controlled Wan & HyDRA reproduction \\
\midrule
Learning rate & $5\times10^{-5}$ & $1\times10^{-5}$ \\
Warm-up & 20 steps & none \\
Scheduler & constant with warm-up & constant \\
Weight decay & $10^{-3}$ & $10^{-2}$ \\
Gradient clipping & 1.0 & none \\
Trainable modules
& self-attn, cross-attn
& self-attn, hydra-memory \\
Camera pathway
& controlled camera input
& HyDRA pose pathway \\
\bottomrule
\end{tabular}
\end{table}

\subsection{Evaluation Split and Aggregation}
\label{app:D2_split}

\noindent \textbf{Group-based evaluation split.}
Clips sharing the same subject motion are grouped using their character
trajectory annotations, and all camera views of a group stay in the same
split. The recorded exposure filter defines the fixed 180-scene subset
used in the main comparison. Its trajectory groups are absent from
earlier training records. Appendix~\ref{app:full_split} reports the 345-scene pool.

\noindent \textbf{Seed aggregation.}
The dynamic-memory results for Baseline, ReentryMem-Train, and
ReentryMem-Full average the scene means from seeds 42 and 43.
The GT-mask reference and controlled camera measurements use seed 42.
Other metrics average the available seed-level scene means.
For a given metric, a seed contributes to the aggregate only when its scene
coverage reaches at least 90\% of the intended evaluation set.
Per-seed results appear in Appendix~\ref{app:per_seed_results}.

\subsection{Released-Model Conditioning Protocol}
\label{app:D3_conditioning}

The video world models in Table~\ref{tab:main_results} receive the same
77-frame ground-truth history through model-specific conditioning adapters.
Table~\ref{tab:D2} documents each adapter alongside the public interface,
architectural support for multi-frame input, and the history conditioning
used to train the released weights. These distinctions specify how the
shared evaluation input is supplied to each model.

\begin{table*}[t]
\centering
\caption{
\textbf{Conditioning-interface audit for video world models.}
``CLI'' indicates whether the public inference interface directly exposes
multi-frame conditioning; ``Arch.'' indicates whether the underlying
architecture can consume multi-frame history; ``Weights'' indicates whether
the released checkpoint was trained with such history.
All main-table results use the 77-frame path in the final column.
For SANA-WM, this path is an architecture-level full-context probe rather
than an in-distribution evaluation of the released weights.
}
\label{tab:D2}
\scriptsize
\resizebox{\textwidth}{!}{
\begin{tabular}{lccccl}
\toprule
Model
& CLI
& Arch.
& Weights
& Native conditioning
& 77-frame evaluation path \\
\midrule
Matrix-Game 3.5
& Yes & Yes & Yes
& pose-conditioned video sequence
& condition video + validation-history controls \\
EchoWM
& No & Yes & Unclear
& first-frame I2V entrypoint
& latent-history injection in our entry wrapper \\
SANA-WM
& No & Yes & No
& first-frame I2V
& clean prefix latents pinned during denoising \\
HY-WorldPlay 1.5
& No & Yes & Yes
& first-frame I2V + autoregressive history
& ground-truth latents prefilled into the AR history \\
LingBot-World-V2
& No & Yes & Yes
& first-frame I2V / causal clean-history cache
& 77-frame ground-truth history preloaded into KV cache \\
\bottomrule
\end{tabular}
}
\end{table*}

We verified that all five released models used the v2v/full-context path
in the main comparison. Each output differed from its i2v counterpart.
The i2v--v2v PSNR ranged from 13.0 to 24.2 dB across the five systems.

\noindent \textbf{Sensitivity to the conditioning pathway.}
We further compare i2v and full-context runs on the 118 scenes available for
both protocols.
Rea-Score is evaluated on all 118 scenes.
The two SC level estimates use each protocol's own valid-reappearance subset,
whereas paired $\Delta$SC and its significance test use only scenes valid under
both protocols.
Table~\ref{tab:D3} reports the resulting paired Wilcoxon tests.

\begin{table*}[t]
\centering
\caption{
\textbf{Sensitivity to the conditioning pathway on 118 common scenes.}
SC levels are computed on each protocol's own $n_G\geq5$ subset.
Paired $\Delta$SC and $p$ use the intersection of the two valid-SC subsets;
$n_{\mathrm{pair}}$ reports that intersection size.
All $p$-values use a paired Wilcoxon signed-rank test.
}
\label{tab:D3}
\resizebox{\textwidth}{!}{
\begin{tabular}{lrrrrrrrr}
\toprule
Model
& Rea-Score (i2v)
& Rea-Score (full)
& $\Delta$Rea-Score
& SC (i2v)
& SC (full)
& paired $\Delta$SC
& $n_{\mathrm{pair}}$
& $p$ \\
\midrule
Matrix-Game
& 85.6 & 88.1 & +2.5
& .7669 & .7704 & +.0046 & 99 & .59 \\
EchoWM
& 91.5 & 89.0 & -2.5
& .7584 & .7630 & +.0065 & 97 & .63 \\
SANA-WM
& 98.3 & 99.2 & +0.8
& .8077 & .7720 & -.0357 & 116 & $1.0\times10^{-4}$ \\
HY-WorldPlay 1.5
& 96.6 & 85.6 & -11.0
& .7409 & .7664 & +.0285 & 98 & .055 \\
LingBot-World-V2
& 94.9 & 98.3 & +3.4
& .7822 & .8080 & +.0275 & 112 & $1.6\times10^{-4}$ \\
\bottomrule
\end{tabular}
}
\end{table*}

The effect of additional context is therefore model-dependent rather than
uniformly beneficial.
For example, full-context conditioning improves SC for LingBot-World-V2, reduces SC
for SANA-WM, and reduces Rea-Score for HY-WorldPlay 1.5.
Table~\ref{tab:main_results} therefore compares released models under the standardized full-context protocol rather than ranking architectures.

\subsection{Camera-Following Control}
\label{app:D4_camera}

We estimate horizontal frame-to-frame displacement using phase correlation.
For each scene, we compute
\begin{align}
\rho_{\mathrm{cam}}
&=
\operatorname{corr}
\left(
\Delta x_{\mathrm{gen}},
\Delta x_{\mathrm{gt}}
\right),
\\
\mathrm{Gain}
&=
\frac{
\sum_t |\Delta x_{\mathrm{gen},t}|
}{
\max\!\left(\sum_t |\Delta x_{\mathrm{gt},t}|,10^{-6}\right)
}.
\label{eq:D_camera_gain}
\end{align}
Before either metric is computed, scenes are discarded if a video is missing,
fewer than eight valid frames remain, or either displacement sequence has
standard deviation below $10^{-6}$.
Both quantities are computed per scene and then averaged across scenes.

Table~\ref{tab:main_results} averages Cam.\ Gain over each method's valid
scenes within the 180-scene subset. LingBot-World-V2 has 176 valid inputs;
the other methods have 180. Controlled camera measurements use seed 42.
For a separate matched diagnostic, we compare ten configurations,
including the GT-mask reference, on their common 176 scenes.
On this set, released world models have Cam.\ Gain $=.344$--$.639$,
while controlled configurations range from $1.032$ to $1.093$.
Across the controlled configurations,
$\rho_{\mathrm{cam}}$ varies only from .960 to .971 while SC and TCM change
measurably.
Thus, differences in dynamic-memory performance among the controlled methods
cannot be explained by differences in camera-following quality alone.

We report Cam.\ Gain in the main table because it directly measures whether the
requested displacement amplitude is executed.
A high $\rho_{\mathrm{cam}}$ only indicates that the temporal shape of the
motion curve is similar; for trajectories that reverse direction, amplitude
errors can partially cancel in accumulated displacement and need not produce
large final drift.
We exclude drift from the primary diagnostics.

\subsection{HyDRA Reproduction}
\label{app:D5_hydra}
The main table uses the official HyDRA architecture and camera pathway,
trained on 27,080 clips for 5,000 updates. Its optimization settings are
listed in Table~\ref{tab:D1}. This reproduced reference uses a different
training scale from the controlled Wan comparison.

\section{Additional Experimental Results}
\label{app:additional}
\setcounter{figure}{0}
\renewcommand{\thefigure}{E\arabic{figure}}
\setcounter{table}{0}
\renewcommand{\thetable}{E\arabic{table}}

This section expands the quantitative and qualitative evidence in
Sec.~\ref{sec:experiments}. We report sampling selectivity, additional
generations, the complete held-out evaluation, transfer to LTX-2.5,
and per-seed and loss-weight analyses. Baseline, Train, and Full follow
the definitions in the main text.

\subsection{Training and Sampling Controls on the Main Test Set}
\label{app:direct_overshooting}

Table~\ref{tab:sampling_controls} compares Baseline, Train, Full, and
direct uniform overshooting on Baseline using the same 180 test scenes
and generation seed 42. Stochastic correction uses seed 0 with the same
scene-dependent seeding rule. All configurations use 50 steps, CFG 5,
sigma shift 5, and $832\times480$ frames at 15 fps. LPIPS averages the
76 generated frames equally. Table~\ref{tab:main_results} separately
averages the dynamic-memory scores over seeds 42 and 43.

Uniform correction acts on all generated latents. Full uses the
entity-trained checkpoint with internal regions, strength $c=8$, and
the sampling-noise gate of 0.92. The comparison examines recovery and
full-frame fidelity together. Strength and spatial coverage vary.

For the Full-minus-uniform $c=4$ comparison, a paired bootstrap over
57 subject--trajectory groups gives an LPIPS difference of $-.0282$
with a descriptive 95\% interval $[-.0323,-.0243]$, and an SSIM
difference of $+.0227$ with interval $[+.0170,+.0283]$.
Each of the 10,000 resamples retains all scenes in a sampled group.
These comparisons support the full-frame fidelity benefit reported in
Sec.~\ref{sec:ablations}.

\subsection{Dose--Response and Selectivity of Localized Sampling}
\label{app:overshoot_dose}

We examine how correction strength and spatial coverage affect recovery
and full-frame fidelity. To display both factors on a common axis, define
the coverage-weighted correction strength
\begin{equation}
d = c\,\bar m,
\label{eq:effective_dose}
\end{equation}
where $c$ is the overshooting strength and $\bar m$ is mean support
occupancy. The validation plot uses $\bar m=0.0201$ for self-localized
correction and $\bar m=1$ for uniform correction. This axis summarizes
strength and coverage; the injected noise variance follows
Eq.~\ref{eq:C_renoise_coeff} at each sampling step.

\begin{figure*}[t]
\begin{minipage}[t]{.485\textwidth}
\centering
\includegraphics[width=\linewidth,height=.78\textheight,keepaspectratio]{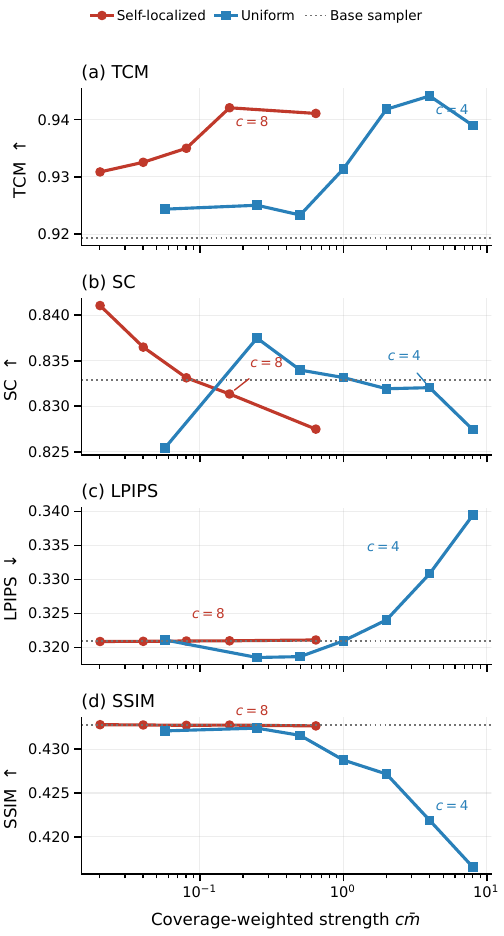}
\caption{\textbf{Sampling selectivity on validation data.}
Panels show TCM, SC, LPIPS, and SSIM versus coverage-weighted strength
$d=c\bar m$; dotted lines denote the base sampler. Markers indicate $c=8$ for self-localized and $c=4$ for uniform correction.}
\label{fig:E1_dose}
\end{minipage}\hfill
\begin{minipage}[t]{.485\textwidth}
\centering
\includegraphics[width=\linewidth,height=.78\textheight,keepaspectratio]{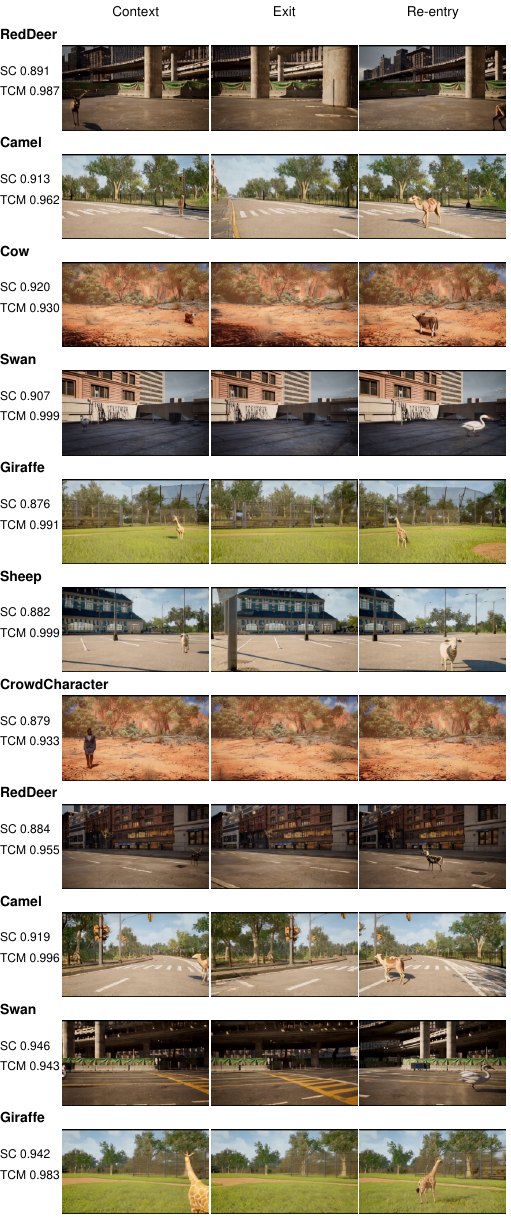}
\caption{\textbf{Additional dynamic re-entry generations.}
Eleven cases show Context, Exit, and Re-entry. SC and TCM beside each row illustrate complementary recovery axes.}
\label{fig:E2_qualitative}
\end{minipage}
\end{figure*}

Figure~\ref{fig:E1_dose} shows temporal-matching gains at low
coverage-weighted strength for self-localized correction. Larger uniform
strengths also improve temporal matching, with greater full-frame change
in LPIPS and SSIM. SC varies with correction strength, so the curves
describe the recovery--fidelity balance across operating points.

\subsection{Additional Qualitative Results}
\label{app:additional_qualitative}

Fig.~\ref{fig:E2_qualitative} provides additional generations spanning diverse
subjects, environments, object scales, and exit--re-entry trajectories.
Each row shows matched camera phases from one generated sequence together
with its scene-level SC and TCM. Here, Context denotes a generated frame
before disappearance.
Further comparisons appear in Appendix~\ref{app:visual_gallery}.

\subsection{Complete 345-Scene Evaluation}
\label{app:full_split}

The main evaluation uses the fixed 180-scene exposure-filtered subset.
We also evaluate these configurations on the broader 345-scene scoring pool.

The complete split preserves the main functional decomposition.
Relative to Baseline, entity-aware training increases SC from .8078 to .8206
and Rea-Score from 96.7 to 98.3.
Applying region-localized sampling leaves SC nearly unchanged
(.8206 to .8203) while increasing TCM from .9189 to .9331.

On the complete pool, self-localized training reaches SC $=.8206$,
within $.0020$ of the GT-mask reference at $.8226$. Both region sources use the same training recipe, with results in Table~\ref{tab:E2_full_split}.

\subsection{Transfer to LTX-2.5}
\label{app:inference_and_transfer}

We test whether both components of ReentryMem transfer beyond the Wan backbone.
For LTX-2.5, we recalibrate only the backbone-specific entity-support readout;
the entity-aware training objective and region-localized sampling construction
remain unchanged.

ReentryMem-Train improves SC from .7134 to .7397.
On the matched valid-scene subset, the paired improvement is
$\Delta$SC$=+.0244$ ($p=8.7\times10^{-5}$, $n=166$).
The corresponding paired TCM change is $+.0081$ ($p=.12$).

Adding region-localized sampling yields SC$=.7409$ and TCM$=.9018$.
Relative to the LTX baseline, the full method gives paired changes of
$\Delta$SC$=+.0239$ ($p=8.5\times10^{-4}$, $n=164$) and
$\Delta$TCM$=+.0173$ ($p=2.0\times10^{-4}$, $n=167$).

The calibration itself is architecture-specific: LTX uses its own support
constants and backbone-specific shape-head selection.
We therefore interpret these results as transfer of the
localize-then-intervene recipe, rather than transfer of a fixed set of Wan
attention heads.

\subsection{Per-Seed Controlled Results}
\label{app:per_seed_results}

For the main controlled comparisons, we average the scene means over seeds 42 and 43. Table~\ref{tab:E4_per_seed} reports per-seed results.

TCM increases in both seeds, from $.9193$ to $.9300$ for seed 42 and
from $.9269$ to $.9336$ for seed 43. The table also reports each seed's
SC and reappearance rate before aggregation. Localized re-noising can
change the number of valid post-entry subject frames and hence the
five-frame Rea-Score decision, as discussed in Sec.~\ref{sec:quantitative}.

\subsection{Sensitivity to the Entity-Loss Weight}
\label{app:alpha_sensitivity}

We fix the entity-loss weight to $\alpha=1$ in all main experiments and
additionally evaluate $\alpha\in\{0.5,1,2\}$ on the 180-scene main evaluation
subset.
For $\alpha=\{0.5,1,2\}$, ReentryMem-Train obtains Rea-Score
$\{97.1,98.9,97.1\}$ and SC $\{.8281,.8388,.8457\}$, while the corresponding
ReentryMem-Full models obtain TCM $\{.9326,.9300,.9339\}$.
Relative to $\alpha=1$, halving the entity weight significantly reduces SC
(paired $\Delta$SC$=-.0128$, $p=.009$), whereas doubling it does not yield a
reliable SC improvement (paired $\Delta$SC$=+.0053$, $p=.46$) and reduces
Rea-Score from $98.9\%$ to $97.1\%$.
TCM varies only modestly across the tested settings.
The main setting, $\alpha=1$, balances SC and reappearance.

\FloatBarrier
\begin{table*}[t]
\centering
\centering
\caption{
\textbf{Controlled comparison on the complete 345-scene evaluation set.}
The larger split preserves the functional separation observed on the 180-scene main test subset:
entity-aware training primarily improves reappearance and identity, whereas
localized sampling primarily improves temporal recovery.
}
\label{tab:E2_full_split}
\resizebox{.75\textwidth}{!}{
\begin{tabular}{lcccccc}
\toprule
Method
& Rea-Score $\uparrow$
& SC $\uparrow$
& TCM $\uparrow$
& SubjCons $\uparrow$
& DSC $\uparrow$
& LPIPS $\downarrow$ \\
\midrule
Baseline
& 96.7
& .8078
& .9098
& .7854
& .8706
& .2951 \\

ReentryMem-Train
& 98.3
& .8206
& .9189
& .7870
& \textbf{.8744}
& .2950 \\

ReentryMem-Full
& 96.4
& .8203
& \textbf{.9331}
& .7857
& .8729
& .2952 \\

GT-Mask Reference
& \textbf{98.6}
& \textbf{.8226}
& .9162
& \textbf{.7877}
& .8720
& \textbf{.2935} \\
\bottomrule
\end{tabular}
}
\par\vspace{10pt}
\begin{minipage}[t]{.485\textwidth}
\centering
\caption{
\textbf{Transfer to LTX-2.5.}
The entity-support readout is recalibrated for the LTX backbone, while the
training objective and localized sampling construction are unchanged.
}
\label{tab:E3_ltx}
\small\setlength{\tabcolsep}{3pt}
\begin{tabular}{lccc}
\toprule
Configuration
& Rea-Score $\uparrow$
& SC $\uparrow$
& TCM $\uparrow$ \\
\midrule
Baseline
& 95.6 & .7134 & .8866 \\

ReentryMem-Train
& 95.0 & .7397 & .8919 \\

ReentryMem-Full
& 94.4 & \textbf{.7409} & \textbf{.9018} \\

GT-Mask Reference
& \textbf{96.7} & .7182 & .8913 \\
\bottomrule
\end{tabular}
\end{minipage}\hfill
\begin{minipage}[t]{.485\textwidth}
\centering
\caption{
\textbf{Per-seed dynamic-memory results on the 180-scene main test subset.}
TCM is evaluated independently of successful reappearance.
GT-Mask Reference is available for seed 42 only.
}
\label{tab:E4_per_seed}
\small\setlength{\tabcolsep}{3pt}
\begin{tabular}{lccc}
\toprule
Configuration
& Rea-Score $\uparrow$
& SC $\uparrow$
& TCM $\uparrow$ \\
\midrule
Baseline, seed 42
& 96.1 & .8186 & .9120 \\
Baseline, seed 43
& 96.1 & .8222 & .9188 \\

ReentryMem-Train, seed 42
& 98.9 & .8388 & .9193 \\
ReentryMem-Train, seed 43
& 99.4 & .8372 & .9269 \\

ReentryMem-Full, seed 42
& 95.6 & .8440 & .9300 \\
ReentryMem-Full, seed 43
& 98.9 & .8316 & .9336 \\

GT-Mask Reference, seed 42
& 98.9 & .8379 & .9239 \\
\bottomrule
\end{tabular}
\end{minipage}
\end{table*}

\section{Experimental Extensions and Visual Results}
\label{app:experiment_extensions}
\setcounter{figure}{0}
\renewcommand{\thefigure}{F\arabic{figure}}
\setcounter{table}{0}
\renewcommand{\thetable}{F\arabic{table}}

We extend the main evaluation to causal attention, describe the expanded
single- and multi-entity training set, and provide additional comparisons
for Sec.~\ref{sec:qualitative_results}.

\subsection{Causal-Attention Evaluation}
\label{app:causal_extension}

\noindent\textbf{Training and attention layout.}
The causal Baseline and Train models start from their respective dense
step-1496 checkpoints and receive 500 further updates on the original
7,976 training clips. Both use seed 42, global batch size 32, learning rate
$10^{-5}$, 20 warm-up updates, and weight decay $10^{-3}$.
Self- and cross-attention weights are optimized. The entity-loss coefficient
is 0 for Baseline and 1 for Train; Full uses the Train weights with
localized correction of strength 8.

Let $T_n$ denote an $n\times n$ lower-triangular matrix. Self-attention over
the 20 observed and 19 target latent frames uses
\begin{equation}
M=\begin{bmatrix}
T_{20} & 0_{20\times19}\\
1_{19\times20} & T_{19}
\end{bmatrix}.
\label{eq:causal_attention_layout}
\end{equation}
All spatial tokens within an allowed frame pair can attend to one another.
Training and generation share this mask. Target frames are jointly denoised, with region extraction normalized over the target segment. This evaluates block-causal attention with joint denoising.

\noindent\textbf{Generation and evaluation.}
Generation uses 77 observed and 76 generated RGB frames at $832\times480$,
15 fps, 50 denoising steps, CFG 5, sigma shift 5, and base seed 42. Full
uses correction seed 0 and a sampling-noise gate of 0.92.
Table~\ref{tab:causal_complete} gives all main-table metrics for the
180-scene subset and the 352 generated clips. Of the latter, 345 satisfy
the dynamic-metric input requirements; Table~\ref{tab:causal_counts}
reports each metric's valid count.

The causal runs use the strict 76-frame generated window. Dense runs retain
the original endpoint convention. Within each setting, Baseline, Train, and Full share the scene list, frame window, and metric implementation.

\begin{table*}[t]
\centering
\caption{\textbf{Complete causal-attention metrics.} The two cohorts are reported separately. Of the 352 generated clips, 345 meet the input requirements for Rea, SC, and TCM. Each metric uses its own valid set.}
\label{tab:causal_complete}
\small\setlength{\tabcolsep}{4pt}
\begin{tabular}{lrrrrrrr}
\toprule
Method & Rea (\%) & SC & TCM & Cam.\ Gain & ObjCons & SubjCons & DSC$_{GT}$ \\
\midrule
\multicolumn{8}{l}{\textit{Main 180-scene subset}} \\
Baseline & 91.67 & 0.7924 & 0.8506 & 1.1119 & 0.6358 & 0.7545 & 0.8600 \\
ReentryMem-Train & 96.67 & 0.8345 & 0.8850 & 1.1521 & 0.6377 & 0.7515 & 0.8655 \\
ReentryMem-Full & 97.22 & 0.8413 & 0.9116 & 1.1485 & 0.6369 & 0.7529 & 0.8656 \\
\midrule
\multicolumn{8}{l}{\textit{All 352 generated clips}} \\
Baseline & 91.30 & 0.7809 & 0.8482 & 1.1105 & 0.6350 & 0.7731 & 0.8615 \\
ReentryMem-Train & 96.81 & 0.8144 & 0.8790 & 1.1411 & 0.6362 & 0.7710 & 0.8650 \\
ReentryMem-Full & 96.23 & 0.8184 & 0.9017 & 1.1397 & 0.6356 & 0.7716 & 0.8657 \\
\bottomrule
\end{tabular}
\end{table*}
\begin{table}[t]
\centering
\caption{\textbf{Valid causal metric counts.} Camera gain, ObjCons, and
SubjCons use all 180 or 352 clips in their respective cohorts.}
\label{tab:causal_counts}
\small\setlength{\tabcolsep}{4pt}
\begin{tabular*}{\linewidth}{@{\extracolsep{\fill}}lrrrr@{}}
\toprule
Method & Rea & SC & TCM & DSC$_{GT}$\\
\midrule
\multicolumn{5}{l}{\textit{Main 180-scene subset}}\\
Baseline & 180 & 165 & 169 & 180\\
Train & 180 & 174 & 174 & 179\\
Full & 180 & 175 & 175 & 179\\
\midrule
\multicolumn{5}{l}{\textit{All 352 generated clips}}\\
Baseline & 345 & 315 & 323 & 352\\
Train & 345 & 334 & 335 & 351\\
Full & 345 & 332 & 333 & 351\\
\bottomrule
\end{tabular*}
\end{table}

\begin{figure}[t]
\centering
\includegraphics[width=\linewidth]{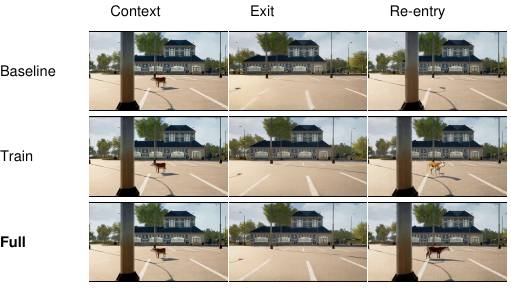}
\caption{\textbf{Re-entry with causal attention.} Matched camera phases
for Baseline, Train, and Full on cow scene 43092. Train and Full use the
entity-weighted step-500 checkpoint; Full additionally applies
localized sampling correction.}
\label{fig:causal_qualitative}
\end{figure}

On the complete pool, training raises Rea-Score from $91.30\%$ to $96.81\%$
and SC from $.7809$ to $.8144$. Full reaches SC $=.8184$ and TCM $=.9017$,
with Rea-Score $=96.23\%$. These results extend the temporal improvement
in Table~\ref{tab:causal_main} to the complete pool.
Figure~\ref{fig:causal_qualitative} provides
a matched qualitative comparison.

\subsection{Single- and Multi-Entity Training}
\label{app:multi_extension}

The expanded dataset contains 10,836 training, 610 validation, and 609 test
clips. The corresponding single/multiple-source-actor counts are
4,066/6,770, 217/393, and 217/392. Baseline and Train both start from
Wan2.2-TI2V-5B and receive 2,034 updates with seed 42, global batch size 32,
and learning rate $5\times10^{-5}$. They share the data, optimization
recipe, and dense attention layout; their entity-loss coefficients
are 0 and 1, respectively.

\newpage
Train extracts a region for each specified caption entity and averages the
additional loss terms over entities. Full uses the Train weights and
corrects the union of the independently extracted regions, following
Sec.~\ref{sec:method}. Figure~\ref{fig:multi_gallery} shows all six selected
multi-entity cases together. These expanded-data comparisons are qualitative. Quantitative tables use the single-entity protocol.

\subsection{Temporal Similarity Profile}
\label{app:temporal_frames}

\begin{figure}[t]
\centering
\includegraphics[width=\linewidth]{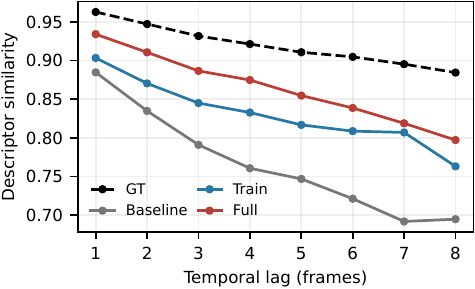}
\caption{\textbf{Post-entry temporal profile.} Descriptor similarity at
lags 1--8 for cow validation scene 23463. Train and Full denote
ReentryMem-Train and ReentryMem-Full.}
\label{fig:temporal_profile_appendix}
\end{figure}

Figure~\ref{fig:qualitative_temporal} compares consecutive post-entry crops
from cow validation scene 23463 using the dense step-1496 models.
Figure~\ref{fig:temporal_profile_appendix} shows descriptor similarity
at lags 1--8. The Full profile approaches the GT curve, consistent
with the visible changes in appearance and pose.

\newpage
\subsection{External Segmentation as Training Supervision}
\label{app:sam2_comparison}

The training-region comparison in Table~\ref{tab:ablations} isolates the
source of spatial supervision. The SAM2-supervised control uses the
original 7,976 training clips. GroundingDINO~\citep{liu2024grounding} detects the target class at
eight fixed anchor frames, and SAM2.1 Hiera Large~\citep{ravi2025sam}
propagates the object through the RGB video. Predictions are cached on
the model's $39\times30\times52$ latent grid. All clips use predicted labels prepared from the supplied subject class
without GT masks, GT boxes, or annotated re-entry boundaries.

The optimizer, schedule, and final step 1496 follow the GT-mask control,
with SAM2 predictions replacing the training-region labels. Training and
generation use seed 42. We generate all 352 test clips and report the
180-scene main subset in Table~\ref{tab:ablations}. Independent SAM3
re-detection and DINOv3 descriptors evaluate recovery. Training masks
are excluded from evaluation.

\newpage
Self-localized and SAM2 supervision yield similar SC, $.8388$ and $.8380$,
respectively. These training-source results use ordinary sampling.
SAM2 label preparation takes 21.95 aggregate GPU-hours; the subsequent
1,496-step training takes 6.22 hours on eight H100 GPUs. The labels are
prepared offline, with no SAM2 forward pass at inference.

ReentryMem also reads regions directly from noisy latents during training
and denoising, before RGB decoding. Using an RGB segmenter at intermediate
steps would require decoding intermediate predictions and additional
segmentation calls. This internal readout operates within the calibrated
noise range in Appendix~\ref{app:C3_noise}.

\subsection{Visual Comparison Gallery}
\label{app:visual_gallery}

Context, Exit, and Re-entry mark matched times across methods,
regardless of subject visibility. Context comes from the supplied
prefix. For held-out HM-World clips, Exit falls within the GT hidden interval.
External cases use the requested departure--return camera phases.

Single-entity cases use step 1496 and multi-entity cases use step 2034.
The controlled grid uses original models for cases 1--4 and expanded-data
models for 5--6. Adapters follow Appendix~\ref{app:D3_conditioning}.
External CG excerpts and WorldMemBench~\citep{zhou2026worldmembench}
materials supply conditioning inputs; displayed futures are generated.
These selected illustrations are separate from official benchmark evaluations.

\FloatBarrier
\twocolumn[{
\begin{minipage}{\textwidth}
\captionsetup{hypcap=false}
\subsubsection{Additional single-entity comparisons}
\centering
\includegraphics[width=\textwidth]{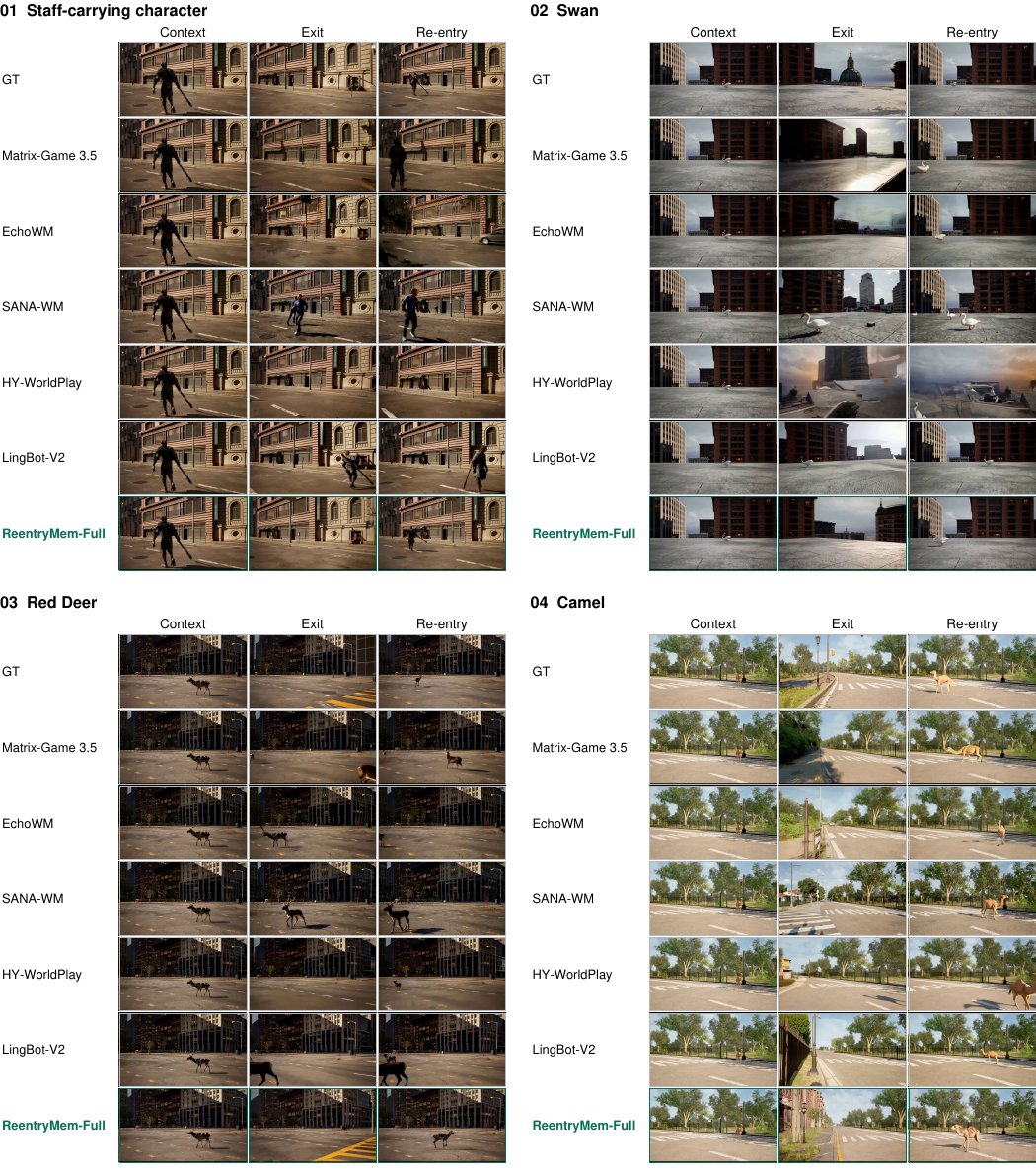}
\captionof{figure}{\textbf{Additional single-entity comparisons.} Four selected
cases compare GT, five released world models, and ReentryMem-Full.
Full frames show matched context, exit, and
re-entry phases for each method.}
\label{fig:single_gallery_1}
\end{minipage}
}]

\twocolumn[{
\begin{minipage}{\textwidth}
\captionsetup{hypcap=false}
\centering
\includegraphics[width=.95\textwidth]{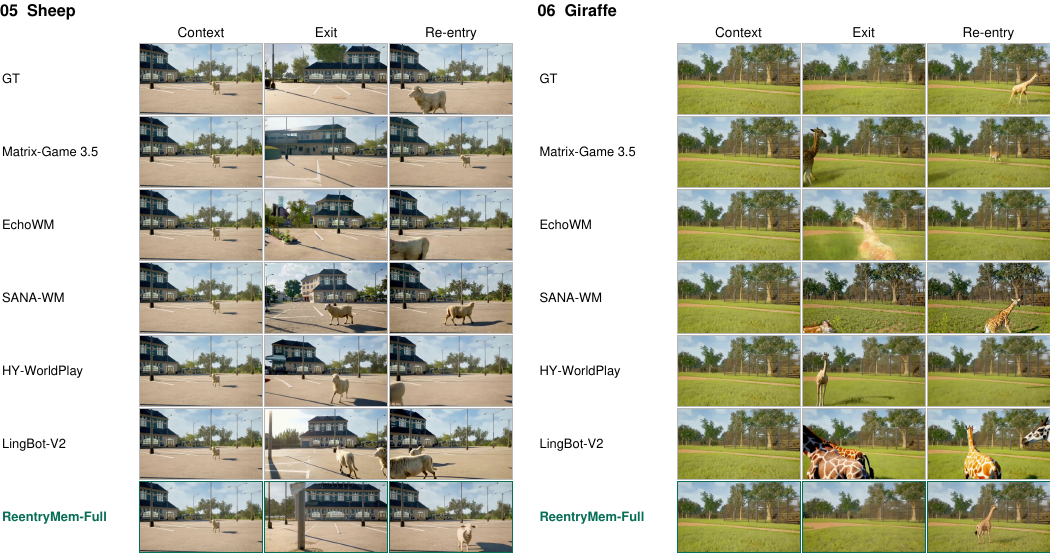}
\captionof{figure}{\textbf{Single-entity comparisons, continued.} Sheep and
giraffe complete the six selected cases from the
original evaluation outputs.}
\label{fig:single_gallery_2}
\subsubsection{Controlled training and sampling comparisons}
\includegraphics[width=.95\textwidth]{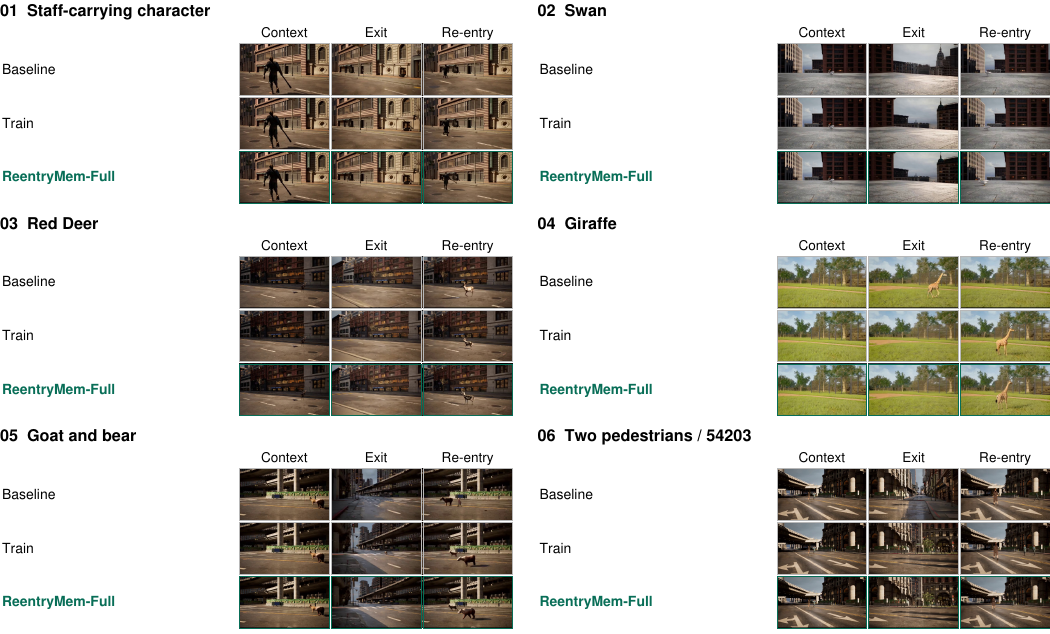}
\captionof{figure}{\textbf{Complementary training and sampling effects.}
Six cases compare Baseline, Train, and Full. Train adds entity-weighted
supervision; Full uses the same weights with
localized sampling correction.}
\label{fig:controlled_gallery}
\end{minipage}
}]

\twocolumn[{
\begin{minipage}{\textwidth}
\captionsetup{hypcap=false}
\subsubsection{Multiple-entity comparisons}
\centering
\includegraphics[width=\textwidth,height=.85\textheight,keepaspectratio]{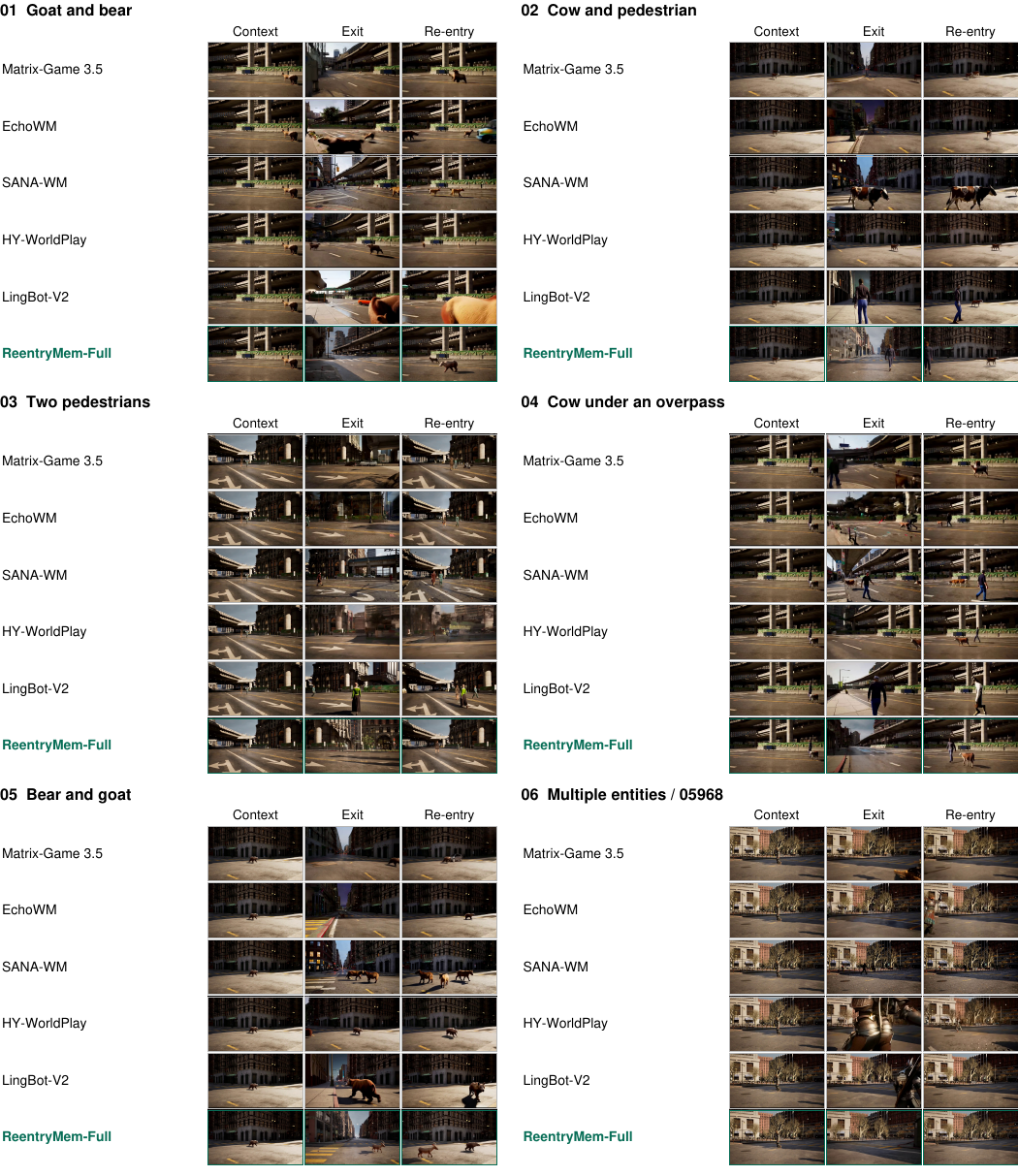}
\captionof{figure}{\textbf{Multiple-entity re-entry.} Six selected cases compare expanded-data ReentryMem-Full with the
same five released models, using matched
camera phases across all methods.}
\label{fig:multi_gallery}
\end{minipage}
}]

\twocolumn[{
\begin{minipage}{\textwidth}
\captionsetup{hypcap=false}
\subsubsection{External interaction and background comparisons}
\centering
\includegraphics[width=\textwidth]{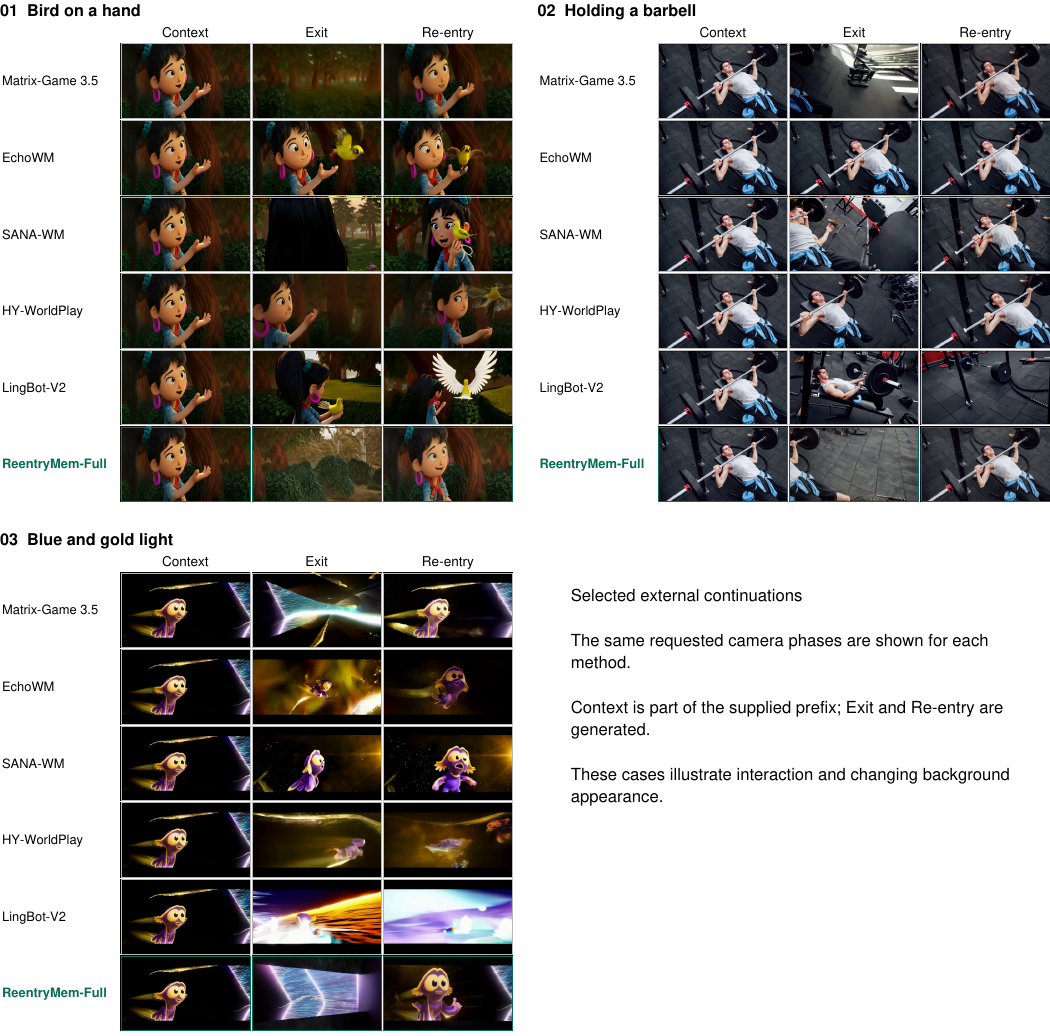}
\captionof{figure}{\textbf{Interaction and changing backgrounds.} The scene titles describe the intended interactions or lighting conditions.
Columns show matched camera phases across methods.}
\label{fig:external_gallery}
\end{minipage}
}]

\twocolumn[{
\begin{minipage}{\textwidth}
\captionsetup{hypcap=false}
\subsubsection{More selected generations}
\centering
\includegraphics[width=\textwidth,height=.85\textheight,keepaspectratio]{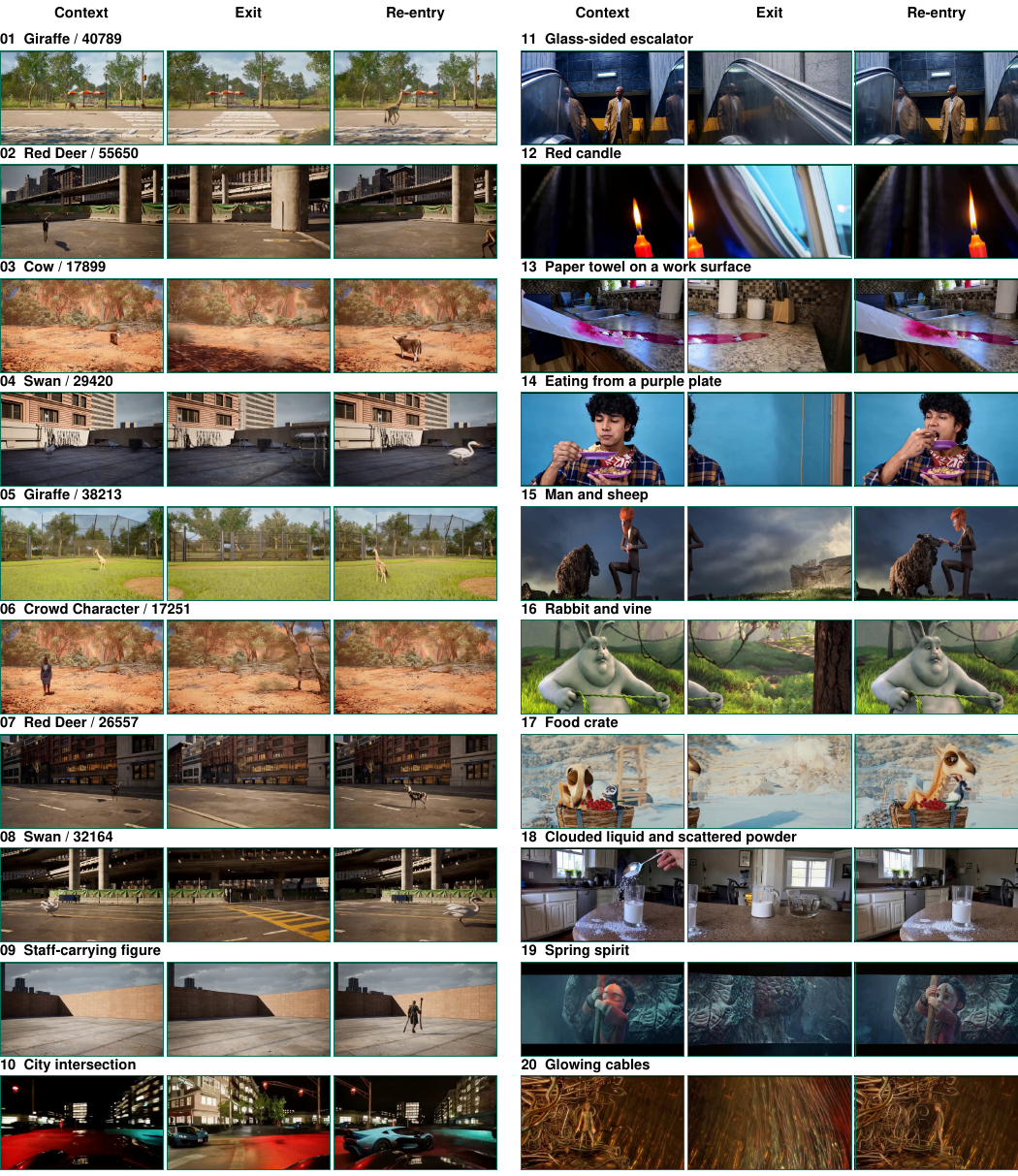}
\captionof{figure}{\textbf{Twenty selected ReentryMem-Full generations.}
Rows show matched Context, Exit, and Re-entry phases across varied scenes.
The city-street example (CityStreet\_004) uses a video prefix adapted from
the synthetic split of MemoBench~\citep{chen2026memobench}.}
\label{fig:more_gallery}
\end{minipage}
}]
\clearpage

\stopcontents[appendices]

\end{document}